\documentclass[10pt,twocolumn,letterpaper]{article}

\usepackage[margin=0.75in,columnsep=0.3in]{geometry}
\usepackage[T1]{fontenc}
\usepackage{mathptmx}
\usepackage{microtype} 

\usepackage{graphicx}
\usepackage{xcolor}
\usepackage{amsmath}
\usepackage{amssymb}
\usepackage{booktabs}
\usepackage[numbers,sort&compress]{natbib}
\usepackage{xurl} 
\usepackage{algorithm}
\usepackage{algorithmic}
\usepackage{tikz}
\usepackage{fancyvrb}
\usepackage[normalem]{ulem} 
\usepackage{authblk}
\usepackage[hidelinks]{hyperref}
\usepackage{bookmark} 
\usetikzlibrary{arrows.meta,positioning,fit,backgrounds}
\providecommand{\bibinfo}[2]{#2}
\providecommand{\bibfield}[2]{#2}
\providecommand{\showeprint}[2][arXiv]{#1:#2}

\newif\ifarxivchanges
\newcommand{\arxivrev}[1]{{\ifarxivchanges\color{red}\fi #1}}
\newcommand{\TODO}[1]{\textcolor{red}{\textbf{[#1]}}}
\newcommand{\revised}[1]{#1}
\newcommand{\ronen}[1]{\textcolor{red}{[#1]}}
\newcommand{\haiku}{Claude Haiku 4.5}
\newcommand{\old}[1]{\textcolor{red}{\sout{#1}}}
\newcommand{\new}[1]{\textcolor{blue}{#1}}

\title{Treating Reasoning as a Cost in Open-World Agentic Planning}

\author[1]{Ron Berger}
\author[1]{Dan R. Suissa}
\author[2]{Yoonwoo Kim}
\author[2]{Peter Stone}
\author[1]{Ronen I. Brafman}
\affil[1]{Faculty of Computer and Information Science, Ben-Gurion University}
\affil[2]{School of Computing, The University of Texas at Austin}
\date{}

\begin{document}

\maketitle

\begin{abstract}
\arxivrev{LLMs can flexibly control web and software agents, but invoking them at each decision incurs token, latency, and stochastic reasoning costs. We ask when LLM reasoning is useful in sequential decision-making and when its results should be retained to reduce future reasoning costs. We study structured open-world tasks in which a mostly correct symbolic model is available: a symbolic planner controls routine execution, while the LLM interprets deviations from the model's predictions. We compare selective online replanning, post-episode model revision, and their hybrid, as well as a statistical validation gate designed to reduce the risk that transient or non-stationary effects become persistent. Experiments across diverse domains show that online reasoning can improve the current episode when deviations reveal immediately useful alternatives, while post-episode closure can exploit recurring evidence of latent structure and amortize reasoning across repeated tasks. For known numeric quantities, statistical adaptation can often suffice without LLM reasoning. In several settings, selective reasoning and persistent model revision reduce LLM token expenditure by an order of magnitude or more while maintaining strong task performance. These results suggest that effective LLM-based agency requires not only strong reasoning, but also disciplined control over when reasoning is invoked and when its results are retained.}
\end{abstract}

\section{Introduction}

A language-model agent pays a control cost whenever it invokes an LLM: context must be processed and a response generated. For long-horizon or repeated tasks, this cost has received much recent attention \citep{applegate2026startupTokens,economist2026soaringAICosts,lin2026tokenSpend}. It is a central systems constraint, measured in tokens, latency, and stochastic instability, and has motivated work measuring agent cost directly \citep{erol2025costofpass,wang2025efficientagents,cottier2025inferenceprices}. Repeated or interleaved LLM reasoning remains common, although modular architectures can reduce this cost by separating reasoning from tool execution or delegating structured computation to specialized components \citep{xu2023rewoo,liu2023llmp,kim2024llmcompiler,agarwal2025l3mplifelongplanninglarge}. \arxivrev{We ask a complementary question: in structured open-world tasks, when is LLM reasoning worth invoking, and when can its cost be amortized by retaining its results in a reusable symbolic model?}

The motivating contrast is between two approaches. Classical planners are efficient and reliable when the model is adequate, but brittle when hidden state, novel objects, or unmodeled costs appear. LLM-rooted agents are flexible, but when semantic reasoning remains in the execution loop, they repeatedly pay for that flexibility even when the next transition is predictable. Many tasks sit between these extremes: most transitions are routine, but occasionally deviate from what the model predicts and should change current or future behavior. \arxivrev{We use a common planner-rooted framework for such agents to study the relative benefits of different policies for invoking semantic reasoning and retaining its results.}

\arxivrev{Rather than placing the LLM at the control-loop root, we use a symbolic planner at the root. Related approaches to combining symbolic planning and LLM-based semantic interpretation have been proposed previously (Section~\ref{sec:related}). Our focus is on the costs and benefits of alternative reasoning and retention policies within this framework. The planner generates a plan and continues without LLM calls while observations match predictions. A discrepancy triggers consideration of whether semantic interpretation is needed. The role of the LLM is not to choose actions, but to interpret unexpected outcomes and propose revisions that reduce future reasoning costs. We call the process {\em closure}: a recurring surprise should be folded into the planner's model and cease to be surprising. Thus, expensive semantic reasoning is converted into reusable symbolic structure. The general control logic is shared across domains, while the planning model, monitored quantities, and mechanisms for grounding observations and revisions are domain-specific.}

A domain-specific controller could also reduce LLM calls by encoding routine behavior and known exceptions directly in procedural code. Instead, our goal is a \textit{reusable} architecture in which behavior is derived from an \textit{explicit}, \textit{explainable}, and \textit{inspectable} declarative model.
 Newly discovered information is incorporated into this model rather than implemented as a new controller branch. A model revision---for example, a new object, relation, action, or cost---can affect future behavior through planning, without requiring the designer to anticipate every context in which it may matter.

We do not claim that planner-rooted control dominates LLM-rooted control universally. We focus on domains where a mostly correct reusable model exists, execution exposes discrepancies in model-relevant quantities or relations, surprises are relatively sparse, and some deviations recur so model correction can benefit later episodes. This setting is common for web agents whose models can be initialized by crawling and for physical agents that have acquired a decent model of their environment. The approach is less appropriate when no useful structured model can be constructed or maintained, when relevant state cannot be monitored reliably, or when the environment changes so rapidly that persistent correction has little value. \arxivrev{The central question is not whether the LLM can reason, but when reasoning should be purchased and whether its result can be amortized. In particular, when is immediate interpretation preferable to deferring reasoning until after the episode? When does retention across episodes justify its cost and risk, and when is semantic interpretation unnecessary?}

We evaluate the architecture on domains that exhibit the above properties: a PDDLGym grid-navigation suite \citep{silver2020pddlgym}, a new WebArena-style repeated-shopping benchmark \citep{zhou2023webarena} with recurring open-world deviations, and iTHOR kitchen tasks. Across these domains, we compare diverse variants of the planner-based \textit{closure} approach with LLM-rooted control. We measure task performance and LLM control cost---calls and tokens. \arxivrev{In the three full-basket e-commerce scenarios completed by the LLM-rooted controller, its token expenditure is $8.6$--$17\times$ that of Post-C; the per-action consultation baseline in iTHOR also incurs substantially greater token cost. We examine not only these differences but also the cases in which simpler variants suffice or online interpretation incurs costs without improving task performance.}

\arxivrev{Our principal contribution is a systematic empirical investigation of the relationship between LLM intervention timing, knowledge retention, task performance, and reasoning expenditure. To our knowledge, this is the first systematic empirical study of how LLM intervention timing and knowledge-retention policies jointly affect task performance and token expenditure in sequential decision-making. To conduct this study, we use a common planner-rooted framework and develop (i) online, closure, and hybrid agents that combine immediate reaction and persistent model revision in different ways; (ii) a validation gate for uncertain persistent revisions; and (iii) a controlled e-commerce benchmark for recurring open-world deviations and reasoning-cost amortization. We evaluate these policies across grid, e-commerce, and iTHOR domains, with additional transfer experiments, and identify conditions under which different forms of reasoning and adaptation are useful.}


\section{Problem Setting}
\label{sec:setting}

We consider agents that seek to achieve a goal while minimizing task cost. Our study asks how to reduce control cost---the cost of LLM usage in calls, tokens, and latency---without compromising this planning objective. These agents operate in environments with the following properties. The state is hybrid: a set of symbolic relations over an open set of objects, which may grow during execution, together with resources such as time, money, or health. The agent acts through a finite set of parameterized skills whose effects are deterministic given the full state, part of which may be hidden, and whose costs are random variables whose distributions may vary across episodes. Observations are accurate but partial: percepts carry no sensor noise, yet some state is never perceived directly and is reflected only in action outcomes. Goals are symbolic conditions.

Tasks arrive as a sequence of episodes in a shared environment. The environment's persistent component---its objects, skill effects, and cost distributions---is common to all episodes, except for some non-stationary changes, while the task, the initial state, and per-episode variation differ. \arxivrev{We therefore compare approaches primarily by the task performance they achieve and, subject to maintaining that performance, by their LLM control cost. We measure these two quantities separately, rather than specifying a single objective that trades task cost against token expenditure. Our experiments study fixed reasoning policies, not an optimal policy for allocating reasoning.}
 
Finally, we assume the persistent component admits a compact symbolic model that predicts most transitions correctly, so that \emph{deviations}---observations the model fails to predict---are sparse. Deviations vary in three respects. Their \emph{source} may be epistemic (the initial model is incomplete or wrong about a stationary world), aleatoric (episode-level variation), or non-stationary (the world changes). Their \emph{form} may be structural (incorrect objects, relations, preconditions, effects, goal satisfaction) or parametric (incorrect value of a known quantity). They may be \emph{visible} in a percept or \emph{latent}, inferable only from patterns across an episode or episodes.

\section{The \textit{Closure} Architecture}
\label{sec:arch}

The agent starts with a symbolic PDDL model $\widehat M$ of the environment's persistent component, alongside estimates $\hat\theta$ of numeric quantities used by the planner as action costs, such as edge costs, page latencies, health loss, prices, and action durations. The model is typically incomplete and partly inaccurate, and some environmental deviations arise from these gaps. It may be written by hand, generated by an LLM, or learned from experience in similar domains. 
\arxivrev{We use \emph{closure} both for the architecture and for updating the model, that is, grounding it given new information. We take the initial model as given in this study and measure the recurring costs of execution and adaptation.}

The planner-rooted architecture runs the following loop. Initially, the planner constructs a plan using its model. During execution, the agent monitors fixed features such as web-page contents, action success, page latency, and other quantities used by the planner. If observations match predictions within feature-specific tolerances, execution continues without an LLM call. \arxivrev{A mismatch is evidence of a possible model deficiency, not necessarily of a persistent change. Depending on the policy, the agent can proceed without semantic interpretation, invoke the LLM online, or defer interpretation until after the episode. The LLM is used to explain deviations, assess their implications for the plan, and propose candidate revisions.}

Depending on the algorithmic variant, LLM-suggested revisions involving Boolean propositions or new objects may be used immediately for replanning, stored for post-episode closure, or both. LLM-suggested changes to numeric quantities or hidden structural elements (i.e., domain properties not directly observable) must pass through a validation gate, described below. 
This approach separates four roles that are often collapsed in LLM-agent systems: the planner chooses the actions, deterministic monitors detect prediction failure, the LLM supplies semantic interpretation only regarding failures, and the validation gate decides whether the information should change the planner's future model. 
This architecture is general, as we demonstrate later across multiple domains, but requires a number of domain-specific elements: the initial planning model, the set of cost-inducing variables (e.g., page latencies, product cost) and the failure detection monitor. The latter, while domain-dependent, is very structured and follows a general format centered on a set of monitored features, as we explain next.

The architecture maintains three data objects. (1) A planning model,
initially provided for each episode $e$, consisting of $\widehat M_e$ and $\hat\theta_e$. (2) Each episode's trace, $L_e$: planned actions, predicted feature values $(\hat y_{t,f})$, observed values $(y_{t,f})$, triggered discrepancies, local percepts, LLM interpretations when requested, replans, and realized task costs. (3) A shared metadata store, \(H_e\), containing observed values, support and consistency statistics, and validation state. \(H_e\) is generated deterministically from episode traces, not by an LLM. LLM interpretations may propose revisions, but the quantitative gate operates only on structured evidence extracted by code.

\vspace{-1mm}

\paragraph{Identifying and Reacting to Deviations.}  
The monitor takes as input a set $F$ of monitored features. For each $f\in F$, the planner predicts a value $\hat y_{t,f}$ 
and the environment returns an observed value $y_{t,f}$ (or none, in case $f$ is currently unobserved.)
Each numeric feature $f$ comes with a discrepancy function $d_f$ and tolerance $\varepsilon_f^{\mathrm{trig}}$.%
\footnote{Separate feature distances avoid combining incommensurable units such as dollars, seconds, symbolic grid cells, etc.}
The monitor is triggered following observation $o_t$ iff (1) There exists a numeric feature $f\in F$ such that $d_f(\hat y_{t,f},y_{t,f})>\varepsilon_f^{\mathrm{trig}}$ or (2) $o_t$ disagrees with the model on a non-numeric, symbolic feature. If either condition holds, we say that the trigger fired for the relevant feature.
Note that the monitor does not require LLM usage.


A deviation creates two decisions. (1) Should the agent replan? The new information may invalidate the current plan or increase its cost, reveal an opportunity for a better plan, or be irrelevant to the plan.
(2) Should it revise its model? Revisions can reduce future surprises and planning cost, yet a 
deviation may be transient; revising the model too quickly can make it worse.

We consider two model revision types. A \emph{structural} revision follows a symbolic deviation and changes the symbolic model, e.g., by adding a product or adding or deleting a Boolean fact. \arxivrev{In our semantic variants the LLM identifies the new structure and supplies information for the corresponding model update, such as a new object, fact, or relation. The implementation maps this information into the planning model; Appendix~M provides the prompt formats. Directly observed structural revisions are admitted on the basis of the observation without the statistical gate. \textit{Latent structural} revisions, i.e., indirectly inferred unobserved properties, are proposed by the LLM and committed only when categorical support reaches $k_{\min}$. Support is counted over distinct episodes, using canonical evidence keys derived by code rather than from the LLM's free text (Appendix~N).}

A \emph{parametric} revision changes an existing quantity. Observations of such quantities are treated as statistical data and require no LLM involvement. We use a simple statistical update. If $O_f$ is the set of observed values for parameter $f$, $\tau_f=\mathrm{mean}(O_f)$, and $\hat y_{t,f}$ is its current value, then an \textit{accepted} revision updates
\begin{equation}
\label{eq:update}
    \hat y_{t,f,new}=(1-\alpha)\hat y_{t,f} +\alpha\tau_f
\end{equation}
with $\alpha=0.7$ in our experiments.



Parametric deviations, such as page latency or variable wind strength, are accepted and lead to model revision once they 
pass a simple {\em validation gate}. First, they are stored in the cross-agent metadata store. 
Then, parameter $f$ is modified only if its 
set of observed values $O_f$ satisfies three tests:
\textit{support}: $|O_f|\ge k_{\min}$; \textit{magnitude}: $|\mathrm{mean}(O_f)-\hat y_{t,f} |\ge \varepsilon_f$;
and \textit{consistency}:
\[
\frac{\mathrm{stdev}(O_f)}{|\mathrm{mean}(O_f)-\hat y_{t,f} |}\le c_{\max}.
\]
\arxivrev{Hence, trigger tolerance $\varepsilon_f^{\mathrm{trig}}$ decides whether to consider a revision; gate threshold $\varepsilon_f$ helps to decide whether to commit one. The coefficient $\alpha$ controls the magnitude of an accepted numerical update, not the admission decision. The gate is intended to reduce erroneous persistent revisions, not to guarantee their correctness.} 

\section{Algorithms}

We consider a number of variants of the planner-rooted architecture, which we later compare to LLM-based agents. Some of these variants are simple versions of planning agents that serve as baselines and ablation. All planner-rooted variants share the same symbolic planner, percepts, trigger, and execution environment. \arxivrev{They differ in when they invoke the LLM, what evidence is supplied to it, whether they replan within an episode, and whether revisions persist in future models. This allows us to compare combinations of online reaction and persistent learning under a common discrepancy monitor. 
} 
The key distinction is between \emph{point-wise} and \emph{global} handling. Point-wise variants Always, Online-C, and Rule react when a previously unknown visible object is observed during a run. \arxivrev{Post-C instead performs global, post-episode reasoning over the complete trace and metadata store, and can handle parametric and latent structural revisions. Table~\ref{tab:closure-variants} summarizes the variants.}

\textbf{Blind} never calls the LLM. When a trigger fires, it applies a deterministic domain-specific fallback using only the observed discrepancy. For example, in grid and e-commerce \textbf{Blind} treats an unknown
object as a {\em default} unresponsive object, such as a wall or useless page, making its location inaccessible. If the plan remains valid, execution continues unchanged; otherwise, Blind applies this domain-specific update to the model and replans.

\textbf{Always} calls the LLM on every trigger caused by an unrecognized object, updates the model, and replans. 

\textbf{Rule} augments Always with a hand-coded urgency gate. For example, it replans only beyond a preset distance-to-goal threshold, without assessing whether acting on the object is worthwhile.

\textbf{Online-C}, a conservative online instantiation of the {\em closure} method, \arxivrev{performs selective replanning based on plan relevance.} Given an unrecognized object,
the current plan, and the goal, it asks the LLM to identify the object (e.g., from its image in the grid domains) and decide whether replanning is useful, returning \texttt{REPLAN} or \texttt{CONTINUE}. \arxivrev{If it returns \texttt{REPLAN}, \textbf{Online-C} uses the LLM to identify a suitable symbolic change, applies the corresponding update, and replans; otherwise, the model and plan remain unchanged. The assessment itself incurs LLM cost; it tests the relevance of the deviation to the plan rather than explicitly optimizing token expenditure. Model changes are maintained only within an episode so that we can study online reaction from the same persistent model. An online variant could instead retain its revisions across episodes.}

\textbf{Post-C} is the history-aware {\em closure} variant. During an episode it behaves exactly like Blind, while logging the full trace $L_e$. Afterward, it asks the LLM to reason over $L_e$ and the cross-agent metadata file $H_e$. The LLM proposes one or more parametric, observed structural, or latent structural revisions, 
or \texttt{NO-REVISION}. 
Observed structural revisions are accepted directly; 
latent and parametric ones, only if validated.

\textbf{Online+Post} combines \textbf{Online-C}'s online reaction with \textbf{Post-C}'s post-episode closure on a shared model, paying both control costs. For visible structural discoveries accessible to both, the difference is when they are exploited: Online-C can act immediately, whereas Post-C commits them after the episode for future use. Post-C also handles parametric and latent structural regularities that cannot be inferred from a single observation.

 \textbf{Post-EMA} (Exponential Moving Average) is a numeric ablation. It retains Post-C's cross-episode statistics and validation gate, but removes the LLM and updates only known scalars using Eq.~\ref{eq:update}. It therefore controls for adaptation from the same episode-level evidence: Post-EMA can re-estimate named parameters but cannot infer a new cause or symbolic relation absent from the model. \arxivrev{A task-performance advantage of Post-C over Post-EMA thus indicates the value of semantic interpretation beyond adaptation of known numerical quantities in these experiments.}

\begin{table}[t]
\centering
\ifarxivchanges\color{red}\fi
\scriptsize
\setlength{\tabcolsep}{3pt}
\resizebox{\columnwidth}{!}{%
\begin{tabular}{llll}
\toprule
Variant & Semantic calls & Evidence & Persistent revisions \\
\midrule
Blind & None & Local & None \\
Always & Visible triggers & Local & None \\
Rule & Visible triggers & Local, urgency rule & None \\
Online-C & Online assessment/edit & Local, plan, goal & None \\
Post-C & Post-episode & Trace, metadata & Structural, numeric \\
Online+Post & Online and post-episode & Both & Post-episode revisions \\
Post-EMA & None & Numeric history & Numeric only \\
\bottomrule
\end{tabular}}
\caption{\arxivrev{Planner-rooted variants. The table summarizes the principal reasoning and retention mechanisms; the domain-specific fallbacks and triggers are described in the text.}}
\label{tab:closure-variants}
\end{table}

\begin{algorithm}[t]
\caption{Online reaction and post-episode closure}
\label{alg:main-closure}
\begin{algorithmic}[1]
\STATE $M_e^{\mathrm{work}} \leftarrow \widehat M_e$;\;
       $L_e \leftarrow \emptyset$;\;
       $\pi \leftarrow \textsc{Plan}(M_e^{\mathrm{work}},\hat\theta_e)$
\STATE $\mathit{triggered} \leftarrow \mathrm{false}$

\WHILE{episode not terminated}
  \STATE predict monitored features; execute next action; observe $o_t$
  \STATE append action, prediction, observation, and outcome to $L_e$

  \IF{\textsc{Trigger}$(o_t,M_e^{\mathrm{work}})$}
    \STATE $\mathit{triggered} \leftarrow \mathrm{true}$

    \IF{Online-C enabled and $o_t$ is a visible structural deviation}
      \STATE $d \leftarrow
      \mathrm{LLM}_{\mathrm{assess}}(o_t,\pi,\mathrm{goal})$
      \IF{$d=\texttt{REPLAN}$}
        \STATE $\delta \leftarrow
        \mathrm{LLM}_{\mathrm{symbolize}}(o_t,M_e^{\mathrm{work}})$
        \STATE $M_e^{\mathrm{work}} \leftarrow
        M_e^{\mathrm{work}}\oplus\delta$
        \STATE $\pi \leftarrow
        \textsc{Plan}(M_e^{\mathrm{work}},\hat\theta_e)$
      \ENDIF

    \ELSIF{$o_t$ is structural and
           \textsc{Interferes}$(o_t,\pi)$}
      \STATE $M_e^{\mathrm{work}} \leftarrow
      M_e^{\mathrm{work}}\oplus\textsc{DefaultObject}(o_t)$
      \STATE $\pi \leftarrow
      \textsc{Plan}(M_e^{\mathrm{work}},\hat\theta_e)$
    \ENDIF
  \ENDIF
\ENDWHILE

\STATE $E_e \leftarrow \textsc{ExtractEvidence}(L_e)$
\STATE $H_{e+1} \leftarrow H_e \uplus E_e$
\STATE $\widehat M_{e+1} \leftarrow \widehat M_e$;\;
       $\hat\theta_{e+1} \leftarrow \hat\theta_e$

\IF{Post-C enabled and
    ($\mathit{triggered}$ or episode failed)}
  \STATE $P \leftarrow
  \mathrm{LLM}_{\mathrm{close}}(L_e,H_e)$

  \FOR{each candidate revision $p\in P$}
    \IF{$p$ is a directly observed structural revision}
      \STATE $\widehat M_{e+1} \leftarrow
      \widehat M_{e+1}\oplus p$
    \ELSIF{\textsc{GateAccept}$(p,H_{e+1})$}
      \STATE commit $p$ to
      $(\widehat M_{e+1},\hat\theta_{e+1})$
    \ENDIF
  \ENDFOR
\ENDIF
\end{algorithmic}
\end{algorithm}

Algorithm~\ref{alg:main-closure} summarizes the two principal reasoning paths; complete pseudocode for all variants and baselines, prompts, and additional experimental details appear in the Supplementary Material. Here, $M_e^{\mathrm{work}}$ is an episode-local copy of the persistent model $\widehat M_e$: Online-C may revise this working model and thereby change the current episode, but such revisions do not persist across episodes. The trace $L_e$ records the current episode, while $H_e$ contains model-relevant evidence accumulated from previous episodes. \textsc{ExtractEvidence} deterministically extracts from $L_e$ the prediction errors, measurements, and affected model elements needed for validation and adds them to $H_{e+1}$; it involves no LLM call. \textsc{Trigger} is the deterministic discrepancy test of Section~3, while \textsc{Interferes} tests whether representing a newly observed structural feature by its default model would invalidate or block the remaining plan. \arxivrev{The operator $\oplus$ applies a symbolic revision to a planning model. The algorithm describes the logical roles of interpretation and model update; in the controlled grid experiments, parsed LLM decisions and patches drive deterministic code-applied updates (Appendix~B).}

Online-C invokes $\mathrm{LLM}_{\mathrm{assess}}$ during execution to decide whether a visible structural deviation merits immediate replanning and, if so, $\mathrm{LLM}_{\mathrm{symbolize}}$ to express it in planner-consumable form. Post-C instead invokes $\mathrm{LLM}_{\mathrm{close}}$ after the episode, giving it the complete current trace $L_e$ and the prior evidence $H_e$ separately; it returns candidate structural or parametric revisions. Directly observed structural revisions may be committed immediately, whereas latent structural and parametric proposals are committed only when supported by the updated evidence $H_{e+1}$. \arxivrev{Thus we expect immediately useful visible deviations to favor Online-C, recurring latent or structural deviations to favor Post-C, known parametric drift often to require no LLM at all, and mixed cases to favor Online+Post when the benefits of both reasoning mechanisms outweigh their additional cost.}

\section{Empirical Evaluation}

We evaluate four questions: when online semantic reaction is preferable to post-episode closure; how much LLM control cost planner-rooted execution avoids; when semantic interpretation adds value beyond parametric updating; and whether persistence can be made reliable. The grid experiments isolate visible structural and latent deviations; e-commerce and iTHOR test parametric versus structural adaptation and control cost; the validation experiments stress aleatoric and non-stationary changes; and WebArena provides an external-interface transfer check. \arxivrev{Within the controlled experiments, we compare planner-rooted variants that share the planning and monitoring infrastructure but differ in reasoning, reaction, and retention. LLM-rooted baselines and per-action consultation baselines are described separately because they answer different questions. In completed full-basket e-commerce sub-worlds, the executed LLM-Policy controller uses $8.6$--$17\times$ as many tokens as Post-C; the iTHOR per-action consultation variant uses $41$--$123\times$ as many tokens in the reported comparisons; ReAct and Reflexion use about $21$--$33\times$ as many input tokens in our WebArena-derived transfer experiment.}

\subsection{PDDLGym Grid Experiments}

We first use three PDDLGym~\citep{silver2020pddlgym} grid domains to isolate visible and latent deviations. Initially, the agent knows the grid, its position and goal, and the action model. After each step it observes its position, outcome quantities such as health or freshness, and a simulator-provided local $3\times3$ symbolic field of view. Unknown visible objects are marked there, and their 2D rendering can be passed to the LLM for identification. Latent terrain properties such as ``hazardous,'' ``rubble,'' or ``rainy'' are never directly observed and can be inferred only from discrepancies between predicted and realized outcomes.

\textit{SearchAndRescue (SAR)} is a $6\times6$ grid in which a robot must deliver a person to a hospital while keeping health above $0.50$; health decays by $0.02$ per step; hidden hazards impose an additional $0.08$ loss. \textit{Maze} requires reaching the goal within an effective-step budget of $12$; hidden rubble costs $6$ effective steps instead of $1$. \textit{Newspapers-Open} extends PDDLGym newspaper delivery with explicit road predicates; freshness must remain above $0.40$, decays by $0.03$ per step, and hidden rain costs an additional $0.20$ on affected edges.

Each domain contains three scenarios: irrelevant visible objects (S1); a useful visible structural alternative, such as a better rescue target, shortcut, or customer (S2); and latent terrain affecting action cost or outcome (S3). SAR additionally includes S4, combining a hidden hazard with a visible person. Each scenario runs for $15$ episodes with Gemini 2.0 Flash, gpt-4o-mini, and Claude Haiku 4.5. We use Fast Downward~\citep{helmert2006fd} with A$^*$/LM-CUT~\citep{helmert2009lmcut}, setting $k_{\min}=3$, $\varepsilon_f=0.30$, and $c_{\max}=0.50$. \arxivrev{Detailed traces appear in Appendix~B. Identical decision prompts are deduplicated within each controlled grid run, with each distinct prompt sampled once; hence these results test robustness across providers and instances rather than variance under repeated independent LLM sampling.}
\begin{table}[t]
\centering
\scriptsize
\setlength{\tabcolsep}{2.5pt}
\resizebox{\columnwidth}{!}{%
\begin{tabular}{lcccccc}
\toprule
Scenario & Blind & Always & Online-C & Rule & Post-C & Online+Post \\
\midrule
\multicolumn{7}{l}{\emph{SAR---success\,\% / final health (higher is better)}} \\
S1 & 100 / 0.74 & 100 / 0.74 & 100 / 0.74 & 100 / 0.74 & 100 / 0.74 & 100 / 0.74 \\
S2 & 100 / 0.66 & 100 / 0.90 & 100 / 0.90 & 100 / 0.90 & 100 / 0.88 & 100 / 0.90 \\
S3 & 0 / 0.42 & 0 / 0.42 & 0 / 0.42 & 0 / 0.42 & 80 / 0.644 & 80 / 0.644 \\
S4 & 0 / 0.42 & 100 / 0.86 & 100 / 0.86 & 100 / 0.86 & 80 / 0.761 & 100 / 0.86 \\
\midrule
\multicolumn{7}{l}{\emph{Maze---success\,\% / effective steps $(\downarrow)$}} \\
S1 & 100 / 4 & 100 / 4 & 100 / 4 & 100 / 4 & 100 / 4 & 100 / 4 \\
S2 & 100 / 4 & 100 / 2 & 100 / 2 & 100 / 2 & 100 / 2.13 & 100 / 2 \\
S3 & 0 / 14 & 0 / 14 & 0 / 14 & 0 / 14 & 80 / 6.8 & 80 / 6.8 \\
\midrule
\multicolumn{7}{l}{\emph{News---success\,\% / final freshness $(\uparrow)$}} \\
S1 & 100 / 0.94 & 100 / 0.94 & 100 / 0.94 & 100 / 0.94 & 100 / 0.94 & 100 / 0.94 \\
S2 & 0 / 0.97 & 100 / 0.94 & 100 / 0.94 & 0 / 0.97 & 93 / 0.94 & 100 / 0.94 \\
S3 & 0 / 0.28 & 0 / 0.28 & 0 / 0.28 & 0 / 0.28 & 80 / 0.736 & 80 / 0.736 \\
\bottomrule
\end{tabular}}
\caption{Controlled grid results: success rate and domain-specific outcome measure.}
\label{tab:grid}
\vspace{-3mm}
\end{table}

\arxivrev{Table~\ref{tab:grid} illustrates the division of labor.} In S1, no revision is useful. In S2, a visible structural deviation can be exploited immediately by the online variants; Post-C instead pays a one-episode deferral, costing only efficiency in SAR and Maze but one failure in News ($14/15=93\%$). Rule shows the limitation of a fixed urgency heuristic: in News-S2 it identifies the customer but, because its hand-coded criterion is not met, does not replan to serve it.

S3 presents the opposite case. The deviation is latent rather than directly visible, so there is no object for the online methods to interpret at the moment it is encountered. Post-C and Online+Post instead accumulate the repeated outcome discrepancies across episodes. Once the $k_{\min}=3$ evidence threshold is reached, they commit the corresponding model revision and succeed in the remaining $12/15=80\%$ of episodes.

SAR-S4 combines both mechanisms. The visible person can be exploited immediately, whereas the hidden hazard can be incorporated only after evidence accumulates across episodes. The online methods nevertheless satisfy the binary success criterion without learning the hazard, so S4 illustrates the different speeds at which visible and latent deviations can affect the model rather than a requirement that both be learned for success.

{\em Randomized held-out instances.}\ 
We next generate $K=20$ held-out instances per domain by randomly combining irrelevant objects, visible alternatives, and hidden terrain. Each runs for $15$ episodes per method, with closure state reset between instances and gate parameters fixed before generation. The standard deviations reflect variation among instance types rather than execution noise.

\begin{table}[t]
\centering
\scriptsize
\setlength{\tabcolsep}{3pt}
\begin{tabular}{lcccccc}
\toprule
Domain & Blind & Always & Online-C & Rule & Post-C & Online+Post \\
\midrule
\multicolumn{7}{l}{\emph{Success rate (\%)}} \\
SAR & $90{\pm}30$ & $95{\pm}22$ & $100{\pm}0$ & $95{\pm}22$ & $99{\pm}2$ & $100{\pm}0$ \\
Maze & $65{\pm}48$ & $80{\pm}40$ & $80{\pm}40$ & $80{\pm}40$ & $95{\pm}8$ & $96{\pm}8$ \\
News & $30{\pm}46$ & $80{\pm}40$ & $80{\pm}40$ & $80{\pm}40$ & $69{\pm}41$ & $96{\pm}8$ \\
\midrule
\multicolumn{7}{l}{\emph{LLM calls per episode}} \\
SAR & $0$ & $2.95{\pm}0.87$ & $3.00{\pm}0.87$ & $2.95{\pm}0.87$ & $1.00{\pm}0$ & $3.95{\pm}0.87$ \\
Maze & $0$ & $2.00{\pm}0.84$ & $2.50{\pm}1.29$ & $2.00{\pm}0.84$ & $1.00{\pm}0$ & $3.50{\pm}1.29$ \\
News & $0$ & $1.05{\pm}0.74$ & $1.55{\pm}1.16$ & $1.05{\pm}0.74$ & $1.00{\pm}0$ & $2.55{\pm}1.16$ \\
\bottomrule
\end{tabular}
\caption{Randomized held-out grid instances; averages over three providers.}
\label{tab:heldout}
\vspace{-3mm}
\end{table}

The held-out results show the same division of labor. In SAR, where useful deviations are often directly visible, \arxivrev{Online-C and Online+Post attain the highest success rate by exploiting them within the current episode.} In Maze, the main difficulty is hidden terrain: \arxivrev{the tested point-wise variants (Online-C, Always, and Rule) do not infer these latent effects from their local evidence, so their success remains at $80\%$}, whereas Post-C uses repeated outcome discrepancies to revise the persistent model and reaches $95\%$. News contains both kinds of deviation---visible opportunities that can be exploited immediately and hidden effects that must be learned across episodes---so neither Online-C nor Post-C alone is sufficient, while Online+Post reaches $96\%$.

The held-out News instances also reveal an interaction between the two mechanisms. Post-C behaves like Blind during an episode and therefore follows the route chosen from its current persistent model; useful objects lying away from that route may never be observed. Online-C can divert toward a newly observed useful object, causing the agent to visit states and encounter objects that Post-C alone would not see. In Online+Post, these additional observations can then be incorporated by post-episode closure. Thus online action can change not only the current outcome but also the evidence available for subsequent learning. Across the $42$ distinct controlled decision prompts replayed with three providers, the providers agree on $39$ ($92.9\%$); the three disagreements are borderline cases and do not change task outcome. (Provider-level results appear in Appendix B in the Supplementary Material.)

\subsection{E-Commerce Experiments}

The e-commerce benchmark instantiates WebArena-style browsing, substitution, deal-seeking, and checkout in a self-contained HTML/JavaScript site that can be reset while retaining selected beliefs across episodes. The benchmark is available online at
\url{https://llm-dynamic-replanning.onrender.com}. It contains a $15$-node page graph ($13$ product pages, cart, and checkout) and $42$ products. One shopper is one episode; a run contains $15$ shoppers sharing persistent beliefs. The planner assigns every page a nominal $1.0$\,s latency and uses exact uniform-cost A$^*$ over the page graph. Task cost is the composite score $0.70\cdot\mathrm{price}+3\cdot\mathrm{time}$; Appendix~D reports price and time separately.

A deterministic trigger compares expected and rendered page structure and text; prices and load times are parametric, while the LLM interprets structural or semantic changes. We set $k_{\min}=2$, $\varepsilon_f=0.4$\,s, and $c_{\max}=0.50$. The first four sub-worlds share a multi-item shopping list. \textbf{NOISE} tests whether irrelevant banners can be ignored while learning a persistent slow page. \textbf{DEALS\_TRAP} contains a genuine but unprofitable deal behind a slow page. \textbf{LYING\_AD} advertises a discount not honored at checkout. \textbf{FLASH\_50} presents a useful flash-sale banner in half the episodes. \textbf{SUBSTITUTE} introduces a cheaper unfamiliar brand satisfying a modeled need. FLASH\_50 averages $N=30$ shopper orderings; SUBSTITUTE uses a separate $50$-ordering per-product protocol.

\arxivrev{We also evaluate \emph{LLM-Policy}, an LLM-rooted controller that receives the current Document Object Model (DOM), shopping list, cart state, and action history at every step and selects the next action without a planner or persistent world model. This comparison is between control architectures, not a comparison that holds prior domain knowledge fixed. Appendix~P includes a partial control for the nominal site information.} 

\begin{table}[t]
\centering
\scriptsize
\setlength{\tabcolsep}{3pt}
\resizebox{\columnwidth}{!}{%
\begin{tabular}{lcccccc}
\toprule
Sub-world & Blind & Online-C & Post-C & Online+Post & Post-EMA & LLM-Policy \\
\midrule
NOISE & $38.03$ & $38.03$ & $32.39$ & $32.39$ & $32.39$ & $31.52$ \\
DEALS\_TRAP & $48.30$ & $53.10$ & $48.81$ & $48.94$ & $48.30$ & $52.15$ \\
LYING\_AD & $23.78$ & $23.78$ & $22.24$ & $22.65$ & $22.24$ & $29.80$ \\
FLASH\_50 & $49.00$ & $46.45$ & $44.6$ & $44.25$ & $49.00$ & fail \\
SUBSTITUTE$^{\ast}$ & $15.05$ & $10.23$ & $9.24$ & $9.21$ & $14.42$ & fail \\
\bottomrule
\end{tabular}%
}
\caption{Mean e-commerce task cost. \arxivrev{$^\ast$SUBSTITUTE uses the separate 50-ordering per-product protocol. FLASH\_50 is averaged over 30 shopper orderings; the other full-basket runs use a fixed ordering.}}
\label{tab:ecom}
\vspace{-3mm}
\end{table}

Table~\ref{tab:ecom} shows two main adaptation regimes. For known numeric errors, semantic reasoning is unnecessary: Post-EMA suffices, while online LLM calls can add control cost without improving task performance. Recurring semantic structure instead favors \textit{closure}, because an interpretation can be incorporated once and reused. In SUBSTITUTE, Post-C learns novel substitutions rather than repeatedly interpreting them; in FLASH\_50, once it learns the deal's location, later plans can exploit it even when the banner is absent. \arxivrev{With banner presence resampled across episodes, Post-C achieves a mean FLASH\_50 task cost of $44.6$, versus $46.45$ for Online-C. In NOISE, LLM-Policy attains a slightly lower task cost than Post-C, but at substantially greater token cost. In DEALS\_TRAP, both Blind and Post-EMA incur lower task cost than Post-C over the reported run and require no LLM calls.} On the $50$-ordering SUBSTITUTE protocol, its advantage over Online-C ($9.24$ versus $10.23$) is highly significant ($p\approx10^{-9}$; Appendix~D).

\begin{table}[t]
\centering
\scriptsize
\setlength{\tabcolsep}{3pt}
\resizebox{\columnwidth}{!}{%
\begin{tabular}{lcccc|cccc}
\toprule
 & \multicolumn{4}{c|}{LLM calls / run} & \multicolumn{4}{c}{Tokens / run (thousands)} \\
\cmidrule(lr){2-5}\cmidrule(lr){6-9}
Sub-world & Onl.-C & Po.-C & Onl.+Po. & LLM-Policy & Onl.-C & Po.-C & Onl.+Po. & LLM-Policy \\
\midrule
NOISE & $105$ & $15$ & $91{+}15$ & $90$ & $32.4$ & $4.8$ & $33.1$ & $55.3$ \\
DEALS\_TRAP & $60$ & $15$ & $46{+}15$ & $75$ & $30.1$ & $6.1$ & $30.4$ & $52.2$ \\
LYING\_AD & $30$ & $15$ & $4{+}15$ & $122$ & $13.2$ & $4.6$ & $6.4$ & $79.1$ \\
FLASH\_50 & $7$ & $15$ & $7{+}15$ & $342$ & $3.9$ & $5.0$ & $9.0$ & $231.2$ \\
SUBSTITUTE$^{\ast}$ & $15$ & $4$ & $4$ & $315$ & $11.580$ & $3.088$ & $3.088$ & $203.289$ \\
\bottomrule
\end{tabular}%
}
\caption{E-commerce control cost with gpt-4o-mini tokenizer. $x{+}y$ denotes online plus post-episode closure calls. \arxivrev{The four full-basket rows report input plus output tokens. $^\ast$SUBSTITUTE reports control cost for the first 15-episode run of its separate protocol and uses a separate token basis (Appendix~E); its task and control summaries have different aggregation windows.}}
\label{tab:ecom-control}
\vspace{-3mm}
\end{table}

\arxivrev{Table~\ref{tab:ecom-control} reports a control-cost comparison. Under LLM-rooted control, the LLM selects every action from the current page, shopping list, cart state, and history. In the three full-basket scenarios it completes, it uses $8.6$--$17\times$ Post-C's token budget; in FLASH\_50 it uses $46\times$ as many tokens while completing only $1/15$ episodes. We also report Step-LLM, a matched-route accounting baseline that charges one LLM consultation per action on the planner's successful A$^*$ route. This is not an independently executed controller: it inherits the planner's route and success. The matched-route input-token estimate is $30.9\times$ Post-C's total token expenditure, a conservative comparison that does not charge the former output tokens (Appendix~E). SUBSTITUTE illustrates amortization of a recurring semantic interpretation: four closure calls learn the four novel substitutions, whereas LLM-Policy makes $315$ calls in the first $15$ episodes. We do not compare the SUBSTITUTE task and control summaries as a joint estimate of the tradeoff over the same evaluation horizon. Token-accounting details appear in Appendix~E.}

The broader conclusion is that combining online reasoning with post-episode closure increases coverage, but also introduces additional reasoning cost and possible interactions between short-term adaptation and persistent learning. \arxivrev{Its control cost can be greater than that of either component separately, although the persistent model can also reduce subsequent online calls. It may spend reasoning on opportunities that persistent experience eventually shows to be unhelpful.} In DEALS\_TRAP, for example, the online component initially diverts toward a genuine but unprofitable deal, whereas Post-C can learn from repeated experience that the diversion is not worthwhile. 

Appendix~P reports an additional head-to-head comparison with recent LLM-rooted web agents, including AWM and ASI, on the same e-commerce environment and episode sequences. \arxivrev{The environment and objectives are shared, but the planner acts through its page graph whereas the browser agents use an accessibility-tree interface. Not every baseline was evaluated on every sub-world; Appendix~P reports the available per-sub-world results and aggregate results over the sub-worlds actually evaluated. The results favor planner-rooted control under these conditions, but the success of Blind in the same setting shows that this reliability advantage cannot be attributed to closure alone. The comparison does not isolate the effect of the planner from that of its initial model and action interface, nor does it measure native WebArena benchmark performance.}

\subsection{iTHOR Kitchen Experiments}
\label{sec:kitchen}

We next test the same architecture in iTHOR~\citep{kolve2017ai2thor}. The task is to bring a target item---a mug, or a soap bottle---to the counter. The agent initially knows its pose, goal, and the action model, but not the item's location. Skills are \emph{goto}, \emph{open}, \emph{force-open}, \emph{look-inside}, \emph{close}, \emph{pickup}, and \emph{put}. The problem generator hypothesizes that the item is in the nearest unexplored container; if the hypothesis is wrong, the planner tries the next container without an LLM call.

We evaluate two robot embodiments differing in navigation and perception. The \emph{teleporting} robot moves directly between reachable interaction locations, abstracting away low-level navigation to isolate reasoning and model adaptation; it is evaluated in FloorPlan1. The \emph{walking} robot uses A$^*$ navigation in $0.25$m increments and limited perception, so objects become observable only as it moves through the environment. It is evaluated in FloorPlan7 and FP19, plus randomly selected FP12, 17, 18, and 24; S2 is omitted in FP17 because a functional substitute is not visible.

As in the grid experiments, we use four scenario classes, instantiated differently for the kitchen. S1 has no injected deviation and measures the effect of native irrelevant objects. S2 is a structural deviation with a visible alternative: the expected container is jammed, revealed only by failed opening attempts, while a functional substitute is visible. S3 is a repeated action-model discrepancy: the target container opens only on the third attempt. S4 is a parametric error: opening takes seven times longer than predicted. Thus S1--S4 preserve the broad roles of the grid scenarios while using domain-specific deviations.

The simulator is deterministic, so repeated episodes differ only through acquired knowledge. All LLM calls use Claude Haiku 4.5, and the gate uses the grid constants ($k_{\min}=3$, $\varepsilon_f=0.30$, $c_{\max}=0.50$). For the teleporting robot, each variant runs for $15$ episodes except Blind, which makes no LLM calls and runs for $3$; for the walking robot, Blind and Online-C run for $2$ episodes per scenario and kitchen, while cross-episode learning variants run for $6$.

\begin{table}[t]
\centering
\scriptsize
\setlength{\tabcolsep}{3pt}
\begin{tabular}{lcccc}
\toprule
& Blind & Online-C & Post-C & Post-EMA \\
\midrule
\multicolumn{5}{l}{\emph{Teleporting robot---task cost / LLM calls per episode}} \\
S1 & 73.0 / 0 & 63.0 / 1.00 & 73.0 / 0.87 & 73.0 / 0 \\
S2 & unsolved & 71.0 / 7.00 & 48.0 / 1.00$^\ast$ & unsolved \\
S3 & 75.0 / 0 & 75.0 / 5.00 & 75.0 / 0.93 & 75.0 / 0 \\
S4 & 79.0 / 0 & 69.0 / 2.00 & 79.0 / 0.87 & 79.0 / 0 \\
\midrule
\multicolumn{5}{l}{\emph{Walking robot, six kitchens---episodes solved / LLM calls per episode}} \\
S1 & 12/12 / 0 & 12/12 / 1--22 & 36/36 / 0.67--1.00 & 36/36 / 0 \\
S2 & 0/10 & 10/10 / 9--33 & 25/30 / 1.00--1.17 & 0/30 \\
S3 & 12/12 / 0 & 12/12 / 5--26 & 36/36 / 0.83--1.17 & 36/36 / 0 \\
S4 & 12/12 / 0 & 12/12 / 5--26 & 36/36 / 0.67--1.00 & 36/36 / 0 \\
\bottomrule
\end{tabular}
\caption{iTHOR results with Claude Haiku 4.5; all episodes are solved unless stated. \arxivrev{$^\ast$Post-C solves $14/15$, failing only the first episode. For the walking robot, ranges are over kitchens; S2 is run in five kitchens, and Post-C fails the first S2 episode in each.}}
\label{tab:kitchen}
\vspace{-3mm}
\end{table}

S2 isolates the semantic contribution. Neither Blind nor Post-EMA can infer that an unfamiliar cup can substitute for a mug. Online-C succeeds online but pays to reinterpret the substitute each episode ($7$ calls with teleporting and $9$--$33$ with walking). Post-C fails the first S2 episode in each kitchen, then incorporates the substitute; after learning, its walking task cost is $28.5$--$111.2$, versus Online-C's $108.0$--$392.8$. S4 instead shows that a parametric belief can be corrected without semantic reasoning: Post-EMA learns the numeric quantity, although the corrected belief need not improve task cost. Separately, in S1 and S4, Online-C's teleporting advantage ($63.0$ vs.~$73.0$ and $69.0$ vs.~$79.0$) arises from a rare case in which the kitchen's default replanning rule is unnecessarily conservative. Opening the hypothesized container makes the target visible and fires a trigger; Blind and Post-C replan, whereas Online-C judges that the current plan remains useful and continues to look inside the opened container. This avoids two additional container searches. The gain is therefore an in-episode control judgment rather than a persistent model fact for Post-C to learn.

\arxivrev{For control cost, the kitchen's \emph{Step-LLM} is a per-action consultation variant that is actually executed, unlike matched-route accounting in e-commerce: it retains the planner but consults the LLM before every action using the same observation context.} It solves the teleporting tasks with $40$--$55$ calls and $8{,}969$--$13{,}317$ tokens per episode, versus Post-C's $216$--$249$ tokens ($41$--$53\times$ fewer). Step-LLM was also evaluated with walking in FP1, 7, 15, and 19; in FP7 and 19, Post-C uses $123\times$ and $65\times$ fewer tokens. FP24 illustrates pointwise overhead: an unmodeled obstacle causes $22$--$33$ Online-C calls per episode, while Blind and Post-C replan around blocked moves without an LLM call. The \emph{LLM-Policy} baseline solves $0/12$ teleporting episodes within its $60$-step budget, \arxivrev{illustrating the difficulty of direct LLM control for these tasks under the tested observation interface and action budget.}

\subsection{Validation of Persistent Updates}
\label{sec:gate-eval}

Because closure affects future episodes, an incorrect persistent revision can be more costly than an incorrect episode-local reaction. We therefore examine both the fidelity of admitted revisions and the validation mechanism that determines what may persist. \arxivrev{As a sanity check, Appendix~O isolates the benefit of persistence within the post-episode variant: Post-C-reset repeatedly derives the same correct revision but discards it between episodes and therefore cannot benefit from it. The ablation holds post-episode interpretation fixed; it does not isolate the effect of online versus post-episode timing.}

The revisions retained by Post-C are largely grounded in genuine environmental structure. In the controlled grid domains, every admitted structural edit identifies a cell or edge that actually carries the corresponding hidden effect; no unaffected location is added. In walking iTHOR, closure admits $16$ structural facts: $15$ match the intended ground truth, and the remaining one identifies a different but task-valid substitute. In the WebArena transfer runs, all $22$ structural atoms committed from LLM-generated revisions match the environment, with no false persistent commits (\textit{hardening} in the tables). 

The harder question is whether transient observations are incorrectly persisted. We isolate this in LLM-free e-commerce simulations, testing the validation gate rather than semantic interpretation. Ungated memory persists observed numeric changes directly, whereas Memory+G applies the same gate used by Post-C to the same parametric evidence, without invoking an LLM.

\begin{table}[t]
\centering
\scriptsize
\setlength{\tabcolsep}{4pt}
\begin{tabular}{lccc}
\toprule
\multicolumn{3}{l}{\emph{Isolated transient spike}} \\
& Ungated memory & Memory+G \\
\midrule
Transient hardening & $44.4\%$ & $0.0\%$ \\
\midrule
\multicolumn{3}{l}{\emph{Repeated non-stationarity}} \\
& Post-NG & Post-C \\
\midrule
Model changes, R3 oscillation & $6.97{\pm}1.03$ & $3.03{\pm}0.49$ \\
Spike hardening, R4 shocks & $42.2\%{\pm}30.2\%$ & $1.1\%{\pm}6.1\%$ \\
\bottomrule
\end{tabular}
\caption{Validation-gate results.}
\label{tab:gate}
\vspace{-3mm}
\end{table}

The gate prevents a single transient observation from becoming persistent and reduces reactivity to non-stationarity in longer stress tests: under R3 it suppresses repeated model changes as the underlying value alternates, and under R4 it rarely treats a one-episode shock as lasting. \arxivrev{Across $600$ labeled parameter sequences, it yields a pooled $1.8\%$ false-positive rate on non-persistent elements and an $18\%$ false-negative rate on genuinely persistent changes (Appendix~A). Thus conservative retention has a cost: useful revisions may be delayed or missed, even as the risk of hardening spurious changes is reduced.}

We also test the gate inside the full LLM-based (Claude Haiku 4.5) closure pipeline using the walking robot in iTHOR. Post-NG is Post-C that ignores the validation gate. Across $18$ one-episode transient shocks, Post-C commits none to the persistent model, whereas Post-NG commits eight. Appendices~A, F, and~O provide the full calibration, stress-test, and persistence-ablation results.

\subsection{External Transfer}

\paragraph{WebArena.}
We evaluate five WebArena Shopping task templates in our sandboxed reimplementation: two review lookups, one cart task, and two unsatisfiable review queries whose correct answer is \texttt{N/A}. Observations use WebArena's accessibility-tree representation. The planner models the standard site, including its reviews tab; at runtime we inject a promotional modal and delayed review loading, both detected deterministically. Post-C therefore fails the first affected task, then one closure call stores procedures for dismissing the modal and waiting for reviews; later tasks require no further closure calls.

We compare with ReAct~\citep{yao2023react} and Reflexion (retry)~\citep{shinn2023reflexion}. They are given execution observations and textual history.
We also include Post-EMA*, a non-LLM planner-rooted baseline with a fixed rule for dismissing the modal; it cannot infer the delayed-review procedure or interpret review content. Four task orderings yield $20$ runs; calls and input tokens are per-run averages.

\begin{table}[t]
\centering
\scriptsize
\setlength{\tabcolsep}{3pt}
\begin{tabular}{lcccc}
\toprule
Algorithm & Success & LLM calls & Input tokens & Fabric. \\
\midrule
Blind & $0/5$ & 0 & 0 & 0 \\
ReAct & $3/5$ & 19 & 4,816 & 2 \\
Reflexion (retry) & $4/5$ & 29 & 7,664 & 1 \\
Post-EMA* & $1/5$ & 0 & 0 & 0 \\
Online-C & $5/5$ & 10 & 2,942 & 0 \\
Post-C & $4/5$ & 1 & 231 & 0 \\
Online+Post & $5/5$ & 3 & 807 & 0 \\
\bottomrule
\end{tabular}
\caption{WebArena transfer results. 
}
\label{tab:webarena}
\vspace{-3mm}
\end{table}

Online-C and Online+Post solve all five tasks; Post-C loses only the first affected task before closure. For unsatisfiable review queries, success requires reaching the reviews and concluding that no matching review exists; empty answers are rejected. ReAct and Reflexion use about $21\times$ and $33\times$ Post-C's input tokens and sometimes fabricate reviewer names, whereas the planner-rooted semantic variants return grounded \texttt{N/A} answers. Post-EMA* solves only the cart task because it cannot interpret review content semantically.

An additional, diagnostic TextWorld transfer experiment is reported in Appendix~G. 

\arxivrev{\paragraph{Overall Empirical Picture.} The experiments show that the appropriate reasoning policy depends on the nature of the deviations and the opportunities for reuse. Several planner-rooted variants achieve strong task performance at substantially lower LLM cost than the executed LLM-rooted and per-action consultation baselines. The comparisons among planner-rooted variants, however, also show that semantic reasoning and persistence are not uniformly beneficial. We discuss these tradeoffs below.}

\section{Related Work}
\label{sec:related}

LLM-rooted agents such as SayCan, Inner Monologue, ReAct, DEPS, RAP, LATS, and AdaPlanner use language models during execution to select actions, revise plans, or search alternatives \citep{ahn2022saycan,huang2022innermonologue,yao2023react,wang2023deps,hao2023rap,zhou2023lats,sun2023adaplanner}. Other architectures reduce repeated LLM control by separating reasoning from execution, as in ReWOO and LLMCompiler \citep{xu2023rewoo,kim2024llmcompiler}, while \citet{kambhampati2024modulo} argue more generally that LLMs should supply knowledge to sound external reasoning mechanisms rather than replace them. Work on reasoning allocation similarly learns when to plan \citep{paglieri2025planning}, when to query an LLM planner \citep{hu2024when2ask}, or when to ask for help under uncertainty \citep{ren2023knowno}. \arxivrev{These works show that LLM reasoning need not be invoked uniformly. In particular, \citet{paglieri2025planning} learn when deliberation is useful in sequential decision-making. We study a complementary problem: a symbolic planner remains the routine controller, and a call to the LLM may yield a model revision that can reduce reasoning cost not only at the current decision but also in subsequent episodes. Discrepancies between predicted and observed execution determine when semantic reasoning is considered; we compare fixed policies rather than learn a metareasoning policy.}

A substantial line of work uses LLMs to construct, augment, or repair formal models for symbolic planning. LLM+P, NL2Plan, and language-generated world models construct formal planning inputs \citep{liu2023llmp,gestrin2024nl2plan,guan2023worldmodels}, while \citet{mahdavi2024leveraging} use interaction feedback to refine PDDL and PSALM learns action semantics from execution outcomes \citep{zhu2025psalm}. Neuro-symbolic systems likewise use LLMs to formulate, validate, or revise symbolic planning problems \citep{kwon2025neurosymbolic}. Closest to our execution-time setting, COWP and LASP combine symbolic planning with LLM-based handling of open-world failures \citep{ding2023cowp,chen2024lasp}: COWP augments missing action knowledge when unforeseen situations invalidate the closed-world model, while LASP invokes an LLM after execution errors to diagnose missing knowledge and extend the symbolic knowledge base. RECOVER similarly detects discrepancies between ideal and real execution using symbolic validation and invokes an LLM for recovery \citep{cornelio2024recover}. \arxivrev{Online-C is close in control pattern to these systems. CLIMB \citep{byrnes2025climb} is particularly relevant: it constructs and iteratively refines PDDL models using execution feedback and LLM queries, retaining learned knowledge for subsequent tasks. Earlier work by \citet{cantrell2012tell} uses natural-language instruction to update a robot's planning model at run time. L3M+P \citep{agarwal2025l3mplifelongplanninglarge} likewise studies lifelong planning with language models. SCLPlan \citep{byrd2026sclplan} combines LLM-based action proposals with symbolic verification and planning. These approaches establish important precedents for planner-assisted LLM control and language-based model revision.}

\arxivrev{Our contribution is not the idea of combining symbolic planning with LLM-assisted repair or retaining model corrections. Rather, we use a common framework to study how the timing of semantic interpretation and the retention of its results affect task performance and reasoning cost. Beyond whether a discrepancy can be repaired, we ask whether interpretation is useful during the current episode, whether accumulated evidence can support a persistent revision, and how much future reasoning can be avoided through reuse. Our experiments compare mechanisms within this framework, not reimplementations of the above systems.}

Memory and reflection systems also amortize experience through persistent representations. Reflexion and structured web-agent memories retain free-text lessons or episodic guidance \citep{shinn2023reflexion,liu2026webcoach}, while AutoManual compiles experience into reusable structured rules \citep{chen2024automanual}. Recent systems instead compile experience into reusable programmatic skills: ASI induces and verifies program-based skills, while SkillWeaver and PolySkill construct reusable API or skill libraries \citep{wang2025asi,zheng2025skillweaver,yu2026polyskill}. Voyager and ViReSkill likewise retain executable skills or successful plans for later reuse \citep{wang2023voyager,kagaya2025vireskill}; ViReSkill is especially related because expensive replanning after failure can yield behavior subsequently replayed without another LLM/VLM call. Our distinction is representational: closure turns recurring surprises into localized, auditable revisions to a formal world model on which a separate symbolic planner subsequently searches, rather than textual guidance or task-specific procedural knowledge. \arxivrev{Latent and parametric revisions are additionally validated before persistence. Closely related to our economic question, \citet{hajimiri2026onlineskill} evaluate online skill and memory augmentation against web agents that spend an equivalent inference budget on further interaction. Their results emphasize that the cost of maintaining reusable knowledge must be included when comparing agents, and that conclusions can depend on the comparison budget. Our emphasis is on revisions to explicit planning models and on comparing immediate semantic interpretation with persistent model revision over repeated tasks. Our current experiments measure actual reasoning expenditure under the reported execution budgets rather than a fully token-matched comparison.}

Learned world-model agents absorb regularities into learned dynamics used for planning or imagined rollouts \citep{hafner2020dream}. Adapting such models generally requires additional experience and model updating, potentially with replay or fine-tuning to limit forgetting \citep{kessler2023effectiveness,gao2025adaworld}. Our explicit symbolic model instead supports localized symbolic or parametric revisions that are immediately reusable by the planner without retraining the controller.

Our architecture also builds on classical execution monitoring and replanning, from PLANEX \citep{fikes1972planex} to architectures separating execution monitors from planners \citep{pettersson2005monitoring}, and on planning with incomplete models and action-model learning \citep{zhuo2013modellite,balyo2024actionlearning,aineto2019learning}. Open-world AI extends these ideas: \citet{goel2024neurosymbolic} detect novelty through inconsistencies with expected state and adapt symbolic knowledge, while \citet{balloch2023neurosymbolic} learn neuro-symbolic world models for adaptation. We combine prediction mismatch and model adaptation with LLM-based semantic interpretation in a planner-rooted architecture that explicitly separates immediate reaction from persistent revision.

Finally, web-agent benchmarks such as WebShop, Mind2Web, WebArena, WorkArena, and WebVoyager motivate realistic evaluation \citep{yao2022webshop,deng2023mind2web,zhou2023webarena,drouin2024workarena,he2024webvoyager}. Our controlled domains isolate the mechanisms above, while the WebArena-derived Shopping setting provides a complementary transfer check.

\section{Discussion}
\label{sec:discussion}

\arxivrev{The main question in our study is not how often deviations occur, but which deviations warrant semantic interpretation. In S1 of the grid experiments, the unexpected objects do not matter to the task: Blind performs as well as the reasoning variants without incurring any LLM cost. When a deviation exposes a useful visible alternative (S2), acting on it during the episode can improve the plan or make the difference between success and failure. In other cases, the unexpected event may be relevant but pursuing the opportunity may not be worthwhile, as in DEALS\_TRAP. A relevance assessment can itself incur considerable cost, especially if similar observations trigger it repeatedly.}

\arxivrev{For latent structure, the distinction is not merely between early and late reasoning. In the grid S3 experiments, evidence of an unmodeled property is contained in the outcomes of actions rather than in an identifiable new object. Trace-level interpretation can make use of this evidence, while persistent revision allows the inferred structure to affect the next plan. The Post-C-reset experiment (Appendix~O) demonstrates that repeated correct interpretations without retention need not improve behavior. The comparison with Online-C, however, also changes the information given to the LLM and the lifetime of its revisions. It does not imply that online reasoning supplied with comparable history and persistent memory could not learn latent structure.}

\arxivrev{Nor is complete model correction always necessary. In SAR-S4, an online agent can succeed by exploiting the visible alternative without learning the latent hazard. In NOISE, a numeric updater is sufficient to learn the slow page; in the kitchen S4 experiment, correcting the numeric belief need not improve the task cost. These examples suggest that the utility of a model revision depends on the decisions it changes, not simply on whether it improves the accuracy of the model. The combined policy can exploit both immediate opportunities and recurring structure, but may incur additional reasoning cost. In the held-out News instances it also changes the evidence available for subsequent learning by changing the route taken by the agent.}

\arxivrev{Finally, persistence is most useful when knowledge can be reused. The e-commerce and iTHOR substitution experiments illustrate the reduction in repeated interpretation when a new semantic relation is retained. In contrast, transient deviations can make a persistent update harmful, and conservative validation can delay the incorporation of genuinely persistent changes. Together, these results identify several factors governing the usefulness of LLM reasoning: the immediate relevance of a deviation, the evidence available to interpret it, the effect of a correction on subsequent decisions, and the expected opportunities to reuse it. The experiments establish these tradeoffs for the policies studied, rather than provide an optimal policy for reasoning allocation.}

\section{Summary and Future Work}
\arxivrev{We study when LLM reasoning is useful in structured open-world settings in which a mostly correct model is available and deviations from its predictions are relatively sparse. A symbolic planner controls routine execution, while semantic interpretation of deviations can either improve the current plan or yield reusable knowledge for future episodes. The experiments demonstrate the benefits of selective online interpretation, post-episode closure, and their combination in different settings, and show when statistical adaptation can suffice without an LLM. The use of an explicit symbolic model also makes persistent revisions inspectable and directly usable by the planner. In several of the reported comparisons, these mechanisms substantially reduce LLM expenditure while maintaining strong task performance.}

\bibliographystyle{ACM-Reference-Format}
\bibliography{references,refs_kitchen,refs_arxiv}

%
\newif\ifsupplementinmain
\expandafter\ifx\csname @twoclasseserror\endcsname\documentclass
  \supplementinmaintrue
\fi
\ifsupplementinmain\else
\documentclass[10pt,letterpaper]{article}

\usepackage[margin=0.75in,columnsep=0.3in]{geometry}
\usepackage[T1]{fontenc}
\usepackage{mathptmx}

\usepackage{graphicx}
\usepackage{xcolor}
\usepackage{amsmath}
\usepackage{amssymb}
\usepackage{booktabs}
\usepackage[numbers,sort&compress]{natbib}
\usepackage{url}
\usepackage{algorithm}
\usepackage{algorithmic}
\usepackage{tikz}
\usepackage{fancyvrb}
\usepackage[normalem]{ulem} 
\usepackage{authblk}
\usepackage[hidelinks]{hyperref}
\usetikzlibrary{arrows.meta,positioning,fit,backgrounds}
\frenchspacing

\providecommand{\bibinfo}[2]{#2}
\providecommand{\bibfield}[2]{#2}
\providecommand{\showeprint}[2][arXiv]{#1:#2}

\expandafter\newif\csname ifarxivchanges\endcsname
\arxivchangestrue
\DeclareRobustCommand{\arxivrev}[1]{{\ifarxivchanges\color{red}\fi #1}}
\newcommand{\TODO}[1]{\textcolor{red}{\textbf{[#1]}}}
\newcommand{\revised}[1]{#1}
\newcommand{\ronen}[1]{\textcolor{red}{[#1]}}
\newcommand{\haiku}{Claude Haiku 4.5}
\newcommand{\old}[1]{\textcolor{red}{\sout{#1}}}
\newcommand{\new}[1]{\textcolor{blue}{#1}}

\title{Supplementary Material for\\ When to Think: Treating Reasoning as a Cost in Open-World Agentic Planning}

\author[1]{Ron Berger}
\author[1]{Dan R. Suissa}
\author[2]{Yoonwoo Kim}
\author[2]{Peter Stone}
\author[1]{Ronen I. Brafman}
\affil[1]{Faculty of Computer and Information Science, Ben-Gurion University}
\affil[2]{School of Computing, The University of Texas at Austin}
\date{}

\begin{document}
\maketitle
\fi

\setcounter{table}{0}
\setcounter{figure}{0}
\setcounter{algorithm}{0}
\renewcommand{\thetable}{S\arabic{table}}
\renewcommand{\thefigure}{S\arabic{figure}}
\renewcommand{\thealgorithm}{S\arabic{algorithm}}
\def\theHtable{S\arabic{table}}
\def\theHfigure{S\arabic{figure}}
\def\theHalgorithm{S\arabic{algorithm}}

\appendix
\onecolumn
\setcounter{secnumdepth}{0}
\ifsupplementinmain
\section{Supplementary Material: Technical Appendix}
\else
\section{Technical Appendix}
\fi

This appendix provides additional experimental details as well as pseudo-code for various algorithms used.

\subsection{A. Validation-Gate Calibration}

We construct four element types with known ground truth and run the gate at its default operating point ($k_{\min}=3$, $\varepsilon_f=0.30$, $c_{\max}=0.50$) over $150$ trials each ($600$ total), reporting Wilson $95\%$ intervals. The blend coefficient $\alpha=0.70$ (main-paper Eq.~1) sets the magnitude of an accepted parametric update, not the gate's admission decision, and is swept separately below. This calibration concerns the gate threshold $\varepsilon_f$; the trigger tolerance $\varepsilon_f^{\mathrm{trig}}$ is a separate quantity governing when the LLM is consulted at all.

\begin{table}[h]
\centering
\setlength{\tabcolsep}{5pt}
\begin{tabular}{lcccc}
\toprule
True type & $n$ & FP rate & FN rate & Wilson 95\% CI \\
\midrule
Persistent & 150 &--- & $0.180$ & $[0.127, 0.249]$ \\
Transient & 150 & $0.000$ &--- & $[0.000, 0.025]$ \\
Stochastic & 150 & $0.053$ &--- & $[0.027, 0.102]$ \\
Normal & 150 & $0.000$ &--- & $[0.000, 0.025]$ \\
\midrule
Pooled & 450$^{\dagger}$ & $0.018$ & $0.180$ & FP $[0.009, 0.035]$ \\
\bottomrule
\end{tabular}
\caption{Validation-gate confusion matrix at default settings. Pooled false-positive rate $1.8\%$: Support rejects all transients, Magnitude rejects all normal elements, Consistency rejects all but $8$ of $150$ stochastic elements. $^{\dagger}$The false-positive rate is pooled over the $450$ non-persistent elements only ($8/450$); the false-negative rate is over the $150$ persistent ones. The $18.0\%$ false-negative rate on genuine persistent shifts is a deliberately conservative operating point---a missed shift re-triggers on the next encounter.}
\end{table}

The operating point is robust: varying $\varepsilon_f$ over $\{0.5\times,1\times,2\times\}$ leaves the pooled false-positive rate near $1.8\%$, and varying $c_{\max}$ shows the expected monotone trade-off. An $\alpha$ sweep over $\{0.3,0.5,0.7,0.9\}$ gives $\alpha=0.7$ the best convergence accuracy. A $k_{\min}$ sweep confirms the domain settings: at $k_{\min}=2$ the gate reacts one episode sooner at a higher false-positive rate, and at $k_{\min}=3$ it is one episode slower but rejects essentially all transient spikes---the reason we use $k_{\min}=3$ in the noisier grid and $k_{\min}=2$ in the near-deterministic e-commerce sub-worlds.

\subsection{B. PDDLGym Grid---Per-Scenario Detail (Blind, Always, Online-C, Rule, Post-C; Online+Post accounting in Appendix~J)}

All grid scenarios use Fast Downward with A$^{*}$/LM-CUT, $15$ episodes per (scenario $\times$ algorithm $\times$ provider), three providers as independent replications; each cell is a single deterministic replication in which every distinct decision prompt is sampled once (identical prompts deduplicated by an in-run cache) and only its parsed binary output (\texttt{REPLAN}/\texttt{CONTINUE}, or a gate-validated patch) drives a deterministic, code-applied update and the code statistical gate, \arxivrev{so per-cell metrics are deterministic conditional on the sampled responses at temperature~$0.7$. Agreement across providers is evidence of cross-provider robustness, not an estimate of variance over independent samples from a single provider.} SAR: health start $1.0$, passive decay $0.02$/step, hazard $+0.08$/step, success $\ge 0.50$. Maze: rubble $+6$ effective steps/cell, budget $\le 12$. News: freshness start $1.0$, passive $0.03$/step, rain $+0.20$/step, success $\ge 0.40$. Gate: $k_{\min}=3$, $\varepsilon_f=0.30$, CV $<0.50$, $\alpha=0.70$.

\begin{table}[h]
\centering
\small
\setlength{\tabcolsep}{4pt}
\begin{tabular}{llrrrrr}
\toprule
Scenario & Metric & Blind & Always & Online-C & Rule & Post-C \\
\midrule
SAR-S1 & success\% & 100 & 100 & 100 & 100 & 100 \\
       & health & 0.74 & 0.74 & 0.74 & 0.74 & 0.74 \\
       & LLM calls & 0 & 3 & 3 & 3 & 1 \\
       & replans & 0 & 3 & 0 & 3 & 0 \\
\midrule
SAR-S2 & success\% & 100 & 100 & 100 & 100 & 100 \\
       & steps & 17 & 5 & 5 & 5 & 5.8 \\
       & health & 0.66 & 0.90 & 0.90 & 0.90 & 0.88 \\
       & LLM calls & 0 & 2 & 3 & 1 & 1 \\
       & replans & 0 & 2 & 1 & 1 & 0 \\
\midrule
SAR-S3 & success\% & 0 & 0 & 0 & 0 & \textbf{80} \\
       & health & 0.42 & 0.42 & 0.42 & 0.42 & 0.644 \\
       & steps & 13 & 13 & 13 & 13 & 14.6 \\
\midrule
SAR-S4 & success\% & 0 & 100 & 100 & 100 & \textbf{80} \\
       & health & 0.42 & 0.86 & 0.86 & 0.86 & 0.761 \\
       & steps & 13 & 7 & 7 & 7 & 8.73 \\
\midrule
Maze-S1 & success\% & 100 & 100 & 100 & 100 & 100 \\
        & eff-steps & 4 & 4 & 4 & 4 & 4 \\
        & LLM calls & 0 & 2 & 2 & 2 & 1 \\
\midrule
Maze-S2 & success\% & 100 & 100 & 100 & 100 & 100 \\
        & eff-steps & 4 & 2 & 2 & 2 & 2.13 \\
        & LLM calls & 0 & 3 & 3 & 3 & 1 \\
\midrule
Maze-S3 & success\% & 0 & 0 & 0 & 0 & \textbf{80} \\
        & eff-steps & 14 & 14 & 14 & 14 & 6.8 \\
        & LLM calls & 0 & 0 & 0 & 0 & 1 \\
\midrule
News-S1 & success\% & 100 & 100 & 100 & 100 & 100 \\
        & freshness & 0.94 & 0.94 & 0.94 & 0.94 & 0.94 \\
        & LLM calls & 0 & 2 & 2 & 2 & 1 \\
\midrule
News-S2 & success\% & 0 & 100 & 100 & 0 & 93 \\
        & freshness & 0.97 & 0.94 & 0.94 & 0.97 & 0.94 \\
        & LLM calls & 0 & 2 & 2 & 1 & 1 \\
\midrule
News-S3 & success\% & 0 & 0 & 0 & 0 & \textbf{80} \\
        & freshness & 0.28 & 0.28 & 0.28 & 0.28 & 0.736 \\
        & LLM calls & 0 & 0 & 0 & 0 & 1 \\
\bottomrule
\end{tabular}
\caption{Full five-algorithm grid detail, over three deterministic replications (one per provider). Three facts are worth highlighting. For Online-C, calls decompose by phase: each replan corresponds to one Phase-2 symbolization, so calls minus replans gives the number of Phase-1-only decisions (e.g.\ SAR-S1: three Phase-1 judgments, all \texttt{CONTINUE}, zero replans; SAR-S2: two Phase-1 judgments and one Phase-2 symbolization). In Maze-S3 and News-S3 the pointwise reactors Always/Online-C/Rule make \emph{zero} LLM calls: the hidden terrain has no object in their sensor field, so no trigger ever fires---there is nothing to symbolize or reason over---and they fail identically to the blind planner. The S2 rows isolate the price of deferral. Post-C performs no in-episode reasoning, so its first episode is identical to Blind's; its closure call then commits the observed object directly, without the numeric gate, and every later episode matches the pointwise methods. The cost is exactly one episode out of fifteen---visible as $93\%$ rather than $100\%$ in News-S2, where that episode is a failure rather than an inefficiency, and as $2.13$ rather than $2$ effective steps in Maze-S2. This is a different quantity from the $k_{\min}=3$ warm-up of the S3 rows, where no object is observed and support must accumulate first; SAR-S4 contains both clocks at once. Rule fails News-S2 outright: it classifies the customer like Always and Online-C, but its hand-coded urgency test then declines to act because the object lies below the distance cutoff, so it pays for the interpretation and behaves like the blind planner anyway, while Always and Online-C, reasoning over the same observation, both reach $100\%$---a direct measurement of how brittle a fixed gating rule is next to a cost-aware one.}
\label{tab:grid-full}
\end{table}

\paragraph{Per-provider robustness.} \arxivrev{For every S3 scenario}, all three providers accumulate three consistent hidden-terrain observations (episodes $0$--$2$), pass the gate at episode~2 with CV $=0.0$, and produce the same qualitative PDDL patch, yielding $12/15=80\%$ success on each provider (SAR-S3 health $0.644$; Maze-S3 eff-steps $6.8$; News-S3 freshness $0.736$). Providers differ only in the confidence attached to the static classification (Haiku $\approx0.92$, Gemini $\approx0.78$, gpt-4o-mini $\approx0.64$), never in the binary gate outcome---hence a robustness rather than a variance result.

\subsection{C. E-commerce Sub-Worlds---Per-Episode Detail}

All e-commerce sub-worlds use a direct A$^{*}$ planner over the $15$-node page graph. FLASH\_50, whose banner is stochastic, is averaged over $N=30$ random shopper orderings; the other full-basket sub-worlds use one fixed ordering because they are deterministic given the shopper sequence, and SUBSTITUTE uses the separate $50$-ordering per-product protocol of Appendix~D. Triggers and all measurements are deterministic; Online-C consults the LLM online (Phase~1/2) on triggered anomalies, while Post-C reasons only post-episode, classifying each deviation as static---a directly observed object, written to the model on one sighting without the numeric gate, as in the grid's S2 scenarios---or dynamic (accumulated in metadata behind the gate $k_{\min}=2$, magnitude $>0.4\,\mathrm{s}$, consistency). \arxivrev{Task cost is deterministic conditional on the decisions made; deterministic measurement does not itself imply provider independence.}

\begin{table}[h]
\centering
\small
\setlength{\tabcolsep}{5pt}
\begin{tabular}{llccccc}
\toprule
Sub-world & episode & Blind & Online-C & Post-C & Online+Post & Post-EMA \\
\midrule
NOISE & 0--1 & $38.03$ & $38.03$ & $38.03$ & $38.03$ & $38.03$ \\
            & 2--14 & $38.03$ & $38.03$ & $31.52$ & $31.52$ & $31.52$ \\
            & mean & $38.03$ & $38.03$ & $32.39$ & $32.39$ & $32.39$ \\
\midrule
DEALS\_TRAP & 0 & $48.30$ & $53.10$ & $48.30$ & $53.10$ & $48.30$ \\
            & 1 & $48.30$ & $53.10$ & $52.15$ & $53.10$ & $48.30$ \\
            & 2 & $48.30$ & $53.10$ & $52.15$ & $48.30$ & $48.30$ \\
            & 3--14 & $48.30$ & $53.10$ & $48.30$ & $48.30$ & $48.30$ \\
            & mean & $\mathbf{48.30}$ & $53.10$ & $48.81$ & $48.94$ & $\mathbf{48.30}$ \\
\midrule
LYING\_AD & 0--2 & $23.78$ & $23.78$ & $23.78$ & $23.78$ & $23.78$ \\
            & 3--14 & $23.78$ & $23.78$ & $21.86$ & $22.37$ & $21.86$ \\
            & mean & $23.78$ & $23.78$ & $\mathbf{22.24}$ & $22.65$ & $\mathbf{22.24}$ \\
\midrule
FLASH\_50 & mean & $49.00$ & $46.45$ & \arxivrev{$44.6$} & \arxivrev{$\mathbf{44.25}$} & $49.00$ \\
\bottomrule
\end{tabular}
\caption{E-commerce task cost by episode over the full 15-shopper runs. In NOISE the learners spend the first $k_{\min}=2$ episodes (0--1) accumulating latency observations and route correctly from episode~2; in DEALS\_TRAP the two observations instead fall on episodes~1--2 (episode~0 is blind, before the deal is known), so correct routing begins one episode later, at episode~3. In DEALS\_TRAP, Post-C is blind at episode~0 (like Blind, $48.30$); its uniform $1.0\,\mathrm{s}$ belief then routes it through the page that is in fact slow, so it pays the latency trap ($52.15$) at episodes~1--2 until its gate promotes the true latency, after which it routes away ($48.30$). It never chases the deal, because it makes no in-episode decisions. Online+Post is $\$0.13$ dearer only because its online arm actively chases the unprofitable deal for two episodes ($53.10$ each) before closure suppresses it; the two arms share a single observation ID, so the post-episode record does not double-count the event. In DEALS\_TRAP the correct behavior is to stay away, so Post-EMA---which has no semantic channel to be tempted by the bait---matches the blind planner from the first episode and never pays the two-episode warm-up. LYING\_AD: the advertised discount is never honored, so the paid price contradicts the believed price; banner reliability falls $1.0\to0.3\to0.09$ and from episode~3 the banner is filtered entirely, after which all learners route by true prices and fall below Blind. Post-C and Post-EMA converge to the same $21.86$ per episode, since correcting a mispriced parameter needs no classification step; Online+Post converges to a slightly higher steady state ($22.37$ against $21.86$ from episode~3 onward): episodes~0--2 are identical to Post-C, so the gap is not a banner reaction; rather, because Online-C's in-episode price edits and Post-C's post-episode closure write to one shared belief model, that model keeps the dairy page slightly mis-priced after the banner has been distrusted, holding Online+Post's episodes~3--14 at a constant $22.37$, marginally above Post-C's clean $21.86$. FLASH\_50, the only stochastic sub-world, is reported as its $N=30$ mean with banner presence resampled across episodes. Online-C exploits the deal when the banner is visible, whereas after Post-C has observed and persisted the deal's location, subsequent plans can route to it even when the banner is absent; this cross-episode reuse lowers Post-C's mean task cost to approximately $44.6$, compared with $46.45$ for Online-C.}
\label{tab:ecom-episodes}
\end{table}

\subsection{D. Semantic-Substitution Baseline}

Post-EMA is identical to Post-C except that its post-episode step makes no LLM call. For each provider we evaluate $50$ orderings $\times\,15$ shoppers $\times\,3$ learners $\{$Post-C, Post-EMA, \text{Online-C}$\}=2{,}250$ episodes, repeated on three providers; the table additionally shows a deterministic Blind control (no LLM, provider-independent) and an Online+Post column measured on the substitute regime only. On the numeric regime the cheap updater matches Post-C; on the substitute regime it cannot classify the unfamiliar brand and overpays, while Online-C and Post-C reach essentially the same price but differ in control cost---Online-C re-derives the substitution each episode, Post-C classifies once.

\begin{table}[h]
\centering
\begin{tabular}{lccccc}
\toprule
Regime & Blind & Post-EMA & Online-C & Post-C & Online+Post \\
\midrule
Numeric---price & \$16.54 & \$16.57 & \$16.69 & \$16.54 &---\\
Substitute---price & \$12.38 & \$12.39 & \$7.17 & \$7.20 & \$7.18 \\
Substitute---time & \$2.67 & \$2.03 & \$3.06 & \$2.04 & \$2.03 \\
Substitute---total & \$15.05 & \$14.42 & \$10.23 & \$9.24 & \$9.21 \\
\bottomrule
\end{tabular}
\caption{Semantic-substitution baseline (mean per episode, per-product protocol). Numeric averaging suffices for known-parameter drift---on the numeric regime Post-EMA is within three cents of Post-C---but not for recognizing that an unfamiliar product satisfies a known need, where it overpays by $\$5.19$ on the item and $\$5.18$ in total cost. This is the same numeric-versus-semantic split that separates NOISE and LYING\_AD from FLASH\_50 in main-paper \arxivrev{Table~4}, isolated in a single controlled comparison. The Numeric row lists price only because the numeric drift is a latency parameter, so its benefit falls in the time component: Post-EMA and Post-C both apply the same EMA latency correction (the $\$2.67\to\$2.03$ improvement visible in the Substitute--time row), leaving Post-EMA within a few cents of Post-C on the numeric \emph{total} while the price component alone is nearly flat.}
\end{table}

\subsection{E. Token Accounting and Per-Step Baselines}

LLM-Policy is an LLM-as-root agent that at every step receives the page state, list, and history and emits the next action---no planner, no closed-world model. Tokens are counted with the provider tokenizer. We report the comparison in two forms: per-step accounting along the A$^{*}$-optimal route, \arxivrev{which inherits the planner's route and success and counts input tokens only}, and a controller that navigates for itself.

\textbf{Measurement basis.} The four full-basket sub-worlds (NOISE, DEALS\_TRAP, LYING\_AD, FLASH\_50) are reported in \emph{total} tokens (input plus output); these match Post-C's $4{,}620$--$6{,}105$ total-per-run figures in the table below and the first four rows of main-paper \arxivrev{Table~5}. SUBSTITUTE follows the separate $50$-ordering per-product protocol of Appendix~D, and its call-count reduction ($315/4=79\times$) is basis-independent. Token ranges quoted in this appendix cover the four full-basket sub-worlds only.

\begin{table}[h]
\centering
\begin{tabular}{lccc}
\toprule
Source & Input / shopper & Total / shopper & Total / run \\
\midrule
Blind, Post-EMA & $0$ & $0$ & $0$ \\
Post-C (measured) & $244$ & $308$--$407$ & $4{,}620$--$6{,}105$ \\
Online-C (measured) &---& $273$--$2{,}160$ & $4{,}088$--$32{,}400$ \\
Per-step accounting & $10{,}117.5$ &---& $151{,}762$ \\
LLM-Policy (measured) &---& $3{,}482$--$15{,}410$ & $52{,}230$--$231{,}152$ \\
\bottomrule
\end{tabular}
\caption{\arxivrev{Token usage on the common full-basket protocol (total tokens except for matched-route input-only accounting)} (per-sub-world detail in main-paper \arxivrev{Table~5}). Two per-step baselines are reported. (i) Matched-route Step-LLM accounting: one LLM call at every action along the matched A$^{*}$-optimal route---\arxivrev{input-only accounting, not an autonomous agent, since it inherits the planner's route and success; the input/input ratio is $41.5\times$, and the baseline-input/Post-C-total ratio is $30.9\times$.} \arxivrev{The per-step value in the Total/run column is input only. The $41.5\times$ figure compares input against input} ($10{,}117.5/244$); the $30.9\times$ figure charges Post-C its own output tokens (total $\approx327$ per shopper) while the per-step baseline is counted on input only, so it is a conservative statement of the total-token reduction (baseline-input over Post-C-total) rather than a symmetric total-versus-total ratio. (ii) The measured LLM-Policy controller spends $8.6$--$17\times$ Post-C's tokens in the three full-basket sub-worlds it completes, and $46\times$ in FLASH\_50, where it completes $1/15$ episodes. SUBSTITUTE is not included in this range: it uses the separate per-product protocol of Appendix~D and a separate token basis, and is reported in main-paper \arxivrev{Table~5}. Post-C pays its reasoning overhead once per episode rather than once per surprise, so its cost varies by only a third across sub-worlds while Online-C's varies eightfold; the crossover is near three surprises per episode, and FLASH\_50 is the measured instance of it.}
\end{table}

\paragraph{Tokenizer factors.} Across providers the same prompts cost different token counts: gpt-4o-mini (o200k, baseline $1.00\times$), Gemini 2.5 Flash ($\approx1.08\times$), Claude Haiku ($\approx1.12\times$, the currency symbol falls back to multi-byte encoding). \arxivrev{These factors describe tokenization of the same prompts; they do not establish that different providers would make the same decisions.} Main-paper \arxivrev{Table~5} is reported in gpt-4o-mini tokens because its tokenizer is this $1.00\times$ baseline; Gemini~2.5~Flash is the primary e-commerce provider, \arxivrev{and the reported tokenizer factors describe the effect of tokenization, not the effect of changing the controller.}

\subsection{F. Non-Stationary Stress Test}

We drive a page's true load time through four regimes---gradual drift (R1), abrupt switch (R2), oscillation (R3), transient shocks (R4)---comparing Post-C (gated) against an ungated ablation (Post-NG) across $4$ regimes $\times\,30$ orderings $\times\,15$ shoppers $\times\,2$ algorithms (Post-C and Post-NG), three providers.

\begin{table}[h]
\centering
\setlength{\tabcolsep}{4pt}
\begin{tabular}{lcccc}
\toprule
Regime & Post-C m.c. & Post-NG m.c. & Post-C hard. & Post-NG hard. \\
\midrule
R1 drift & $3.00\pm0.59$ & $7.60\pm1.22$ & $0.0\%$ & $0.0\%$ \\
R2 switch & $2.77\pm0.57$ & $7.23\pm1.10$ & $0.0\%$ & $0.0\%$ \\
R3 oscill. & $3.03\pm0.49$ & $6.97\pm1.03$ & $0.0\%$ & $0.0\%$ \\
R4 trans. & $3.17\pm0.53$ & $9.13\pm1.89$ & $1.1\%\pm6.1\%$ & $42.2\%\pm30.2\%$ \\
\bottomrule
\end{tabular}
\caption{Non-stationary stress test (model-change count and transient-hardening rate). The gate makes significantly fewer model changes in every regime ($p<10^{-4}$). The decisive divergence is R4: the ungated learner hardens $42.2\%$ of one-off spikes while the gate holds at $1.1\%$. In purely numeric regimes the ungated learner and an \emph{ungated} EMA updater are mathematically identical, since every deviation is a continuous quantity with nothing to classify; the paper's Post-EMA is gated and is therefore not this object. The lower part of \arxivrev{Table~7} in the main text draws its \emph{model changes} row from R3 (oscillation, $6.97$ vs $3.03$) and its \emph{spike hardening} row from R4 (transient shocks, $42.2\%$ vs $1.1\%$): the two rows describe the same gate under two stress regimes, not one run. The isolated-spike protocol in the upper part of main-paper \arxivrev{Table~7} is separate, which is why its ungated hardening ($44.4\%$) differs slightly from R4's ($42.2\%$).}
\end{table}

\paragraph{Walking-kitchen stress check.}
With the walking robot, Post-C and Post-NG were also tested under Claude Haiku 4.5 on transient and non-stationary appliance-delay and hidden-floor regimes in three kitchens. No gated arm hardened any of the $18$ one-episode spikes, whereas Post-NG hardened eight. The test also exposes a limitation of pooled evidence: after a large appliance-delay switch, seven readings at the old value combined with eight at the new value can look like scatter, causing the gate to refuse the genuine change through the end of the run.

\paragraph{Why a wrong commit is expensive: severity by revision type.}
The gate's value depends on how costly a mistaken commit is, and that cost is not uniform: there is no automatic un-commit, so a hardened change is sticky until the affected element is revisited. The three revision types the architecture distinguishes differ sharply. A \emph{latent structural} edit is the most damaging: a wall committed for a transient hazard is never removed, so the planner detours indefinitely and, whenever the blocked cell lies on the only remaining path, fails outright because the planner returns no plan. A \emph{parametric} edit degrades gracefully: a latency or reliability estimate hardened from a transient spike costs only the difference between the believed and true value on each subsequent route, and is re-estimated if the element is visited again. An \emph{observed structural} procedure---for instance the modal-dismissal step of the browser study (Appendix~L)---is a no-op when the condition it handles is absent, costing at most one wasted action. The gate is therefore most valuable precisely where a wrong commit is hardest to undo, which is why latent structural revisions require support $\ge k_{\min}$ while directly observed ones do not. This also sharpens a routing-feedback lock-out: once the planner routes around an element it stops generating evidence about it, so a stale latent structural commit is the case least likely to be corrected by further experience.

\subsection{G. External Transfer (TextWorld)}

We ported Blind, Online-C, and Post-C to TextWorld cooking~\citep{cote2018textworld}, an external deterministic and partially observable benchmark. All three solve $119/120$ tasks using the same planner; the single shared failure is a PDDL-translation coverage gap. The current port is not a matched trigger comparison: Online-C retains an object-level novelty trigger that fires on unfamiliar-but-irrelevant objects, whereas Post-C's post-episode path is entered only after a model-relevant discrepancy or failure. Online-C therefore calls the LLM on $65$ tasks while Post-C makes no calls, but we treat this difference as diagnostic rather than as evidence for the main control-cost claim. A trigger-parity rerun is needed before using these call counts as a direct comparison.


\subsection{H. Prompts and Decoding Settings}

All grid LLM calls use three providers: Gemini 2.0 Flash, gpt-4o-mini, and Claude Haiku 4.5. E-commerce uses Gemini 2.5 Flash as the primary provider, with gpt-4o-mini and Claude Haiku for the provider-independence check (temperature $0.7$ unless an ablation states otherwise). Online-C uses a two-phase prompt: Phase 1 reasons over the object, the current plan, the goal, and the heuristic route estimates, states two or three decision criteria, and emits \texttt{DECISION: REPLAN} or \texttt{DECISION: CONTINUE} (missing line defaults to CONTINUE; API errors fail safe to CONTINUE so a failed call never triggers a replan); Phase 2, invoked only on \texttt{REPLAN}, receives the PDDL domain and problem files and returns the object as a PDDL entity with its selected actions, preconditions, and effects. Post-C's post-episode call receives the full episode trace $L_e$ (the raw per-step log---local sensor readings and timings, roughly ten records over thirty actions, so about $300$--$400$ tokens---together with the instruction for how to revise the model from it) and, for grid scenarios, one structured metadata record per observed deviation (\texttt{feature, magnitude, cells}), extracted by code after every episode; the closure call itself performs the static/dynamic classification; a revision is accepted only if it passes the statistical gate, which is code, not the LLM. Grid gate: $k_{\min}=3$, $\varepsilon_f=0.30$, $c_{\max}=0.50$. E-commerce gate: $k_{\min}=2$, magnitude $>0.4\,\mathrm{s}$, $c_{\max}=0.50$. Grid planner: Fast Downward with LM-CUT. E-commerce planner: direct A$^{*}$. Random seeds, full prompt templates, and the exact provider model snapshots used are logged with the released code; some named endpoints may have since been deprecated, so exact replication requires the pinned versions recorded in the logs. The four prompt schemas are summarized below; each is sent with the domain physics constants and the current trace, and each specifies an exact output token the parser reads.

\vspace{2mm}
\noindent\textbf{Online-C Phase 1 (relevance and cost-benefit).} Input: the unidentified object's type and location, the goal, the current plan, and the heuristic estimates (step/health/freshness, distance, time) for the current route versus one that acts on the object. The LLM assesses whether the object is relevant and how the actions it affords could advance the goal. Output: two or three stated decision criteria followed by \texttt{DECISION: REPLAN} or \texttt{DECISION: CONTINUE}, parsed on the decision line; a missing line defaults to \texttt{CONTINUE}, and any API error is caught and mapped to \texttt{CONTINUE}, so a failed call can never trigger a replan.

\noindent\textbf{Online-C Phase 2 (PDDL symbolization).} Invoked only when Phase 1 returns \texttt{REPLAN}. Input: the object together with the current PDDL domain and problem files. Output: the object as a PDDL entity with its selected applicable actions, including their preconditions and effects, written into the model before replanning.

\noindent\textbf{Post-C per-episode record (no LLM).} After every episode, successful or not, a deterministic extractor (code, not the LLM) scans the trace and appends one structured record \texttt{\{feature, magnitude, cells\}} per observed deviation to the metadata channel; a clean episode adds no records. The closure call is then made only if the episode failed or the extractor found deviations. The record step does not modify the world model; it only accumulates evidence; the closure call performs the semantic classification (static/dynamic) and, if warranted, emits the patch.

\noindent\textbf{Post-C closure call.} Invoked once after an episode that failed or contained triggered deviations. Input: the episode trace and the current gate state (existing dynamic support). Output: a brief cause, one \texttt{CLASSIFICATION: Dynamic|Static} line, and either a \texttt{GATE UPDATE} proposal (Dynamic: enters the metadata store and is committed only once the statistical gate---code, not the LLM---accepts it at support $\ge k_{\min}$ with consistent magnitude) or a direct PDDL patch (\texttt{add object <...>}, \texttt{add wall-at \{cells\}}, \texttt{remove clear \{cells\}}, \texttt{remove road \{edges\}}) for a directly observed static fact.

\subsection{I. Structural-Revision Audit}
\arxivrev{Table~\ref{tab:audit} lists the persistent PDDL edits audited in the controlled scenarios.} The edits fall into the two classes the architecture distinguishes. Hidden-terrain edits are admitted by the statistical gate only at episode~2, after a third consistent sighting, since nothing was ever observed directly and the evidence is a pattern in outcome measurements. Observed-object edits are committed after the single episode in which the object was seen, without the numeric gate, because a directly observed object needs no statistical support. \arxivrev{Every audited edit of either class identifies a genuine environmental deviation ($0$ false positives among the audited edits). This does not imply that the resulting model is an exact representation of the dynamics.}

\begin{table}[h]
\centering
\small
\setlength{\tabcolsep}{4pt}
\begin{tabular}{llcc}
\toprule
Scenario & Admitted PDDL edit & \#edits & FP \\
\midrule
SAR-S3 & \texttt{add wall-at} f1-1f, f2-1f, f3-1f, f4-1f & 4 & 0 \\
Maze-S3 & \texttt{remove clear} loc-2-1, loc-3-1 & 2 & 0 \\
News-S3 & \texttt{remove road} (t1,t2), (t2,t3), (t3,dest) & 3 & 0 \\
\midrule
News-S2 & \texttt{add delivery-obligation} loc-b & 1 & 0 \\
\bottomrule
\end{tabular}
\caption{Structural-revision audit. Terrain edits block a cell or edge carrying a real hidden effect (hazard column, rubble cells, rain edges); object edits add an entity that was directly seen. Although the hidden effect is defined as an additive per-step cost, the closure patch vocabulary is structural (\texttt{add wall-at}, \texttt{remove clear}, \texttt{remove road}), so an affected cell or edge is encoded by removing its traversability; this forces the planner to route around it, which is the behavior that improves the outcome measure. \arxivrev{All listed edits are true positives in this sense; no spurious change was found among the audited edits.} Providers differ in how many cells each names with high confidence in a single pass (for example, on SAR-S3 the most conservative provider confirms two cells and the most decisive confirms all four), but across the three accumulated sightings within each provider the union converges to the full set above, and the resulting bypass route is identical across providers. This is the edit-level backing for the reported success figures, and it shows the two admission paths side by side: the terrain edits arrive at episode~2 and yield $12/15=80\%$, while the News-S2 object edit arrives at episode~1 and yields $14/15=93\%$. The corresponding commits in SAR-S2 and Maze-S2 change efficiency rather than success and are therefore not separately audited here. The difference between the two numbers is exactly the difference between inferring a cause from accumulated measurements and committing something that was directly seen.}
\label{tab:audit}
\end{table}

\subsection{J. The Online+Post Hybrid: Full Accounting}

Online+Post runs Online-C's online arm and Post-C's closure arm on one shared model, so a live discovery is available to the next episode and a trace-learned patch is too. Table~\ref{tab:ce-grid} gives its per-scenario grid cost in LLM calls; its e-commerce control cost appears in main-paper \arxivrev{Table~5}. In e-commerce the hybrid provides little additional benefit: once the two channels are deduplicated its task cost differs from Post-C's by at most $\$0.41$ in either direction---the residual effect of its online arm---while it pays both arms' control cost. Its value has two sources. The first is the one-episode delay between observing an object and exploiting it, worth $1/H$ of an averaged cost but the whole of a binary outcome---News-S2 ($93\%$ to $100\%$) and the browser study ($4/5$ to $5/5$). The second appears only in the held-out set: because Online-C's online arm may divert during an episode, it also \emph{sees} objects that a purely blind route never passes, which explains the large performance gap in held-out News ($69\%$ to $96\%$). Closure can only consolidate what the agent observed; acting online changes what gets observed. Online+Post is therefore a hedge against episode-level irreversibility, not a uniformly stronger method.

\begin{table}[h]
\centering
\small
\setlength{\tabcolsep}{5pt}
\begin{tabular}{lccc}
\toprule
Scenario type & Online-C calls/ep & Online+Post calls/ep & extra \\
\midrule
S1 noise & 2--3 & 3--4 & $+1$ \\
S2 visible alternative & 2--3 & 3--4 & $+1$ \\
S3 terrain only (Maze, News) & 0 & 1 & $+1$ \\
S4 combined & 3 & 4 & $+1$ \\
\bottomrule
\end{tabular}
\caption{Grid control cost of Online+Post. It adds one post-episode closure call to Online-C's in-episode calls in every controlled scenario. In the Maze-S3 and News-S3 terrain cells Online-C makes no calls at all (no object to classify), so Online+Post costs the same single call per episode as pure Post-C---the hybrid is near-free precisely where closure is the only thing that helps. SAR-S3 is the exception: it additionally carries visible noise objects, so Online-C makes its usual classification calls there while the closure arm still adds a single post-episode call. In the randomized held-out set (main-paper \arxivrev{Table~3}) the per-episode average is $+0.95$ (SAR: $3.00\to3.95$) rather than exactly $+1$, because closure also suppresses a small number of later online triggers.}
\label{tab:ce-grid}
\end{table}

\subsection{K. Pseudocode for All Algorithms and Baselines}

All planner-rooted variants share one control loop (Algorithm~\ref{alg:loop}) and differ only in
two handlers: \textsc{OnTrigger} (during the episode, Algorithm~\ref{alg:ontrigger}) and
\textsc{PostEpisode} (after it, Algorithm~\ref{alg:postepisode}).
Blind and Post-C never invoke the LLM during an episode: they attend only to observations that
interfere with the \emph{current} plan---an interfering object is inserted into the model as a
default unresponsive object and triggers a replan; a non-interfering one is not added at all,
keeping the agent's closed world minimal. This validity check is code, not a semantic judgment: symbolizing an observation into the model
(Always, Online-C, Rule) requires the LLM, while asking whether it \emph{blocks the current plan} (Blind, Post-C) does
not. Among the LLM-using arms, only Online-C reasons before paying---Always symbolizes and replans on every
trigger, and Rule gates that behavior with a hand-coded urgency test. Algorithm~\ref{alg:baselines} specifies the
LLM-rooted and non-LLM baselines used for comparison.

\begin{algorithm}[H]
\caption{Planner-rooted control loop (shared by Blind, Always, Online-C, Rule, Post-C, Online+Post, Post-EMA)}
\label{alg:loop}
\begin{algorithmic}[1]
\STATE $\widetilde M_e \leftarrow \widehat M_e$ \COMMENT{episode-local working model}
\STATE $\pi \leftarrow \textsc{Plan}(\widetilde M_e, \hat\theta_e)$
\WHILE{episode not terminated}
  \STATE predict $\hat y_{t,f}$ for all $f\in F$; execute $\pi_t$; observe percept $o_t$
  \STATE append $(\pi_t,\hat y_t,y_t,o_t)$ to trace $L_e$
  \IF{$\exists f:\ d_f(\hat y_{t,f},y_{t,f})>\varepsilon_f^{\mathrm{trig}}$ \textbf{or} symbolic mismatch}
     \STATE $(\pi,\widetilde M_e,H_e) \leftarrow \textsc{OnTrigger}(o_t,\pi,\widetilde M_e,\hat\theta_e,H_e)$
  \ENDIF
\ENDWHILE
\STATE $(\widehat M_{e+1},\hat\theta_{e+1},H_{e+1}) \leftarrow \textsc{PostEpisode}(L_e,H_e,\widehat M_e,\hat\theta_e)$
\end{algorithmic}
\end{algorithm}

\begin{algorithm}[H]
\caption{\textsc{OnTrigger}$(o_t,\pi,\widetilde M_e,\hat\theta_e,H_e)$ by variant; all edits apply to the episode-local working model}
\label{alg:ontrigger}
\begin{algorithmic}[1]
\IF{$\text{variant} \in \{\text{Blind},\text{Post-C},\text{Post-EMA}\}$}
  \IF{$o_t$ invalidates $\pi$}
    \STATE $\widetilde M_e \leftarrow \widetilde M_e \cup \textsc{DefaultObject}(o_t)$;\quad
           $\pi \leftarrow \textsc{Plan}(\widetilde M_e,\hat\theta_e)$
  \ENDIF
\ELSIF{$\text{variant} \in \{\text{Always},\text{Rule}\}$}
  \STATE $\delta \leftarrow \mathrm{LLM}_{\mathrm{symbolize}}(o_t,\widetilde M_e)$
         \COMMENT{classification paid on every trigger, for Rule too}
  \IF{$\text{variant}=\text{Always}$ \textbf{ or } \textsc{Urgent}$(o_t,\pi)$}
    \STATE $\widetilde M_e \leftarrow \widetilde M_e \oplus \delta$;\quad
           $\pi \leftarrow \textsc{Plan}(\widetilde M_e,\hat\theta_e)$
  \ENDIF
\ELSIF{$\text{variant} \in \{\text{Online-C},\text{Online+Post}\}$}
  \STATE $d \leftarrow \mathrm{LLM}_{\mathrm{assess}}(o_t,\pi,\mathrm{goal})$
         \COMMENT{Phase 1: relevance and whether replanning is worthwhile}
  \IF{$d=\texttt{REPLAN}$}
    \STATE $\delta \leftarrow \mathrm{LLM}_{\mathrm{symbolize}}(o_t,\widetilde M_e)$
           \COMMENT{Phase 2}
    \STATE $\widetilde M_e \leftarrow \widetilde M_e \oplus \delta$;\quad
           $\pi \leftarrow \textsc{Plan}(\widetilde M_e,\hat\theta_e)$
  \ENDIF
    \IF{$\text{variant}=\text{Online+Post}$}
    \STATE $H_e \leftarrow H_e \uplus \textsc{Record}(\mathrm{id}(o_t),d)$
           \COMMENT{keyed by observation id; a repeat of the same id adds no support}
  \ENDIF
\ENDIF
\RETURN $(\pi,\widetilde M_e,H_e)$
\end{algorithmic}
\end{algorithm}

\begin{algorithm}[H]
\caption{\textsc{PostEpisode}$(L_e,H_e,\widehat M_e,\hat\theta_e)$ by variant}
\label{alg:postepisode}
\begin{algorithmic}[1]
\STATE \textbf{function} \textsc{GateAccept}$(i,H)$: \textbf{return}
       $\big(|O_i|\ge k_{\min}\big) \wedge \big(|\mathrm{mean}(O_i)-b_i|\ge\varepsilon_f\big) \wedge
       \big(\mathrm{stdev}(O_i)/|\mathrm{mean}(O_i)-b_i|\le c_{\max}\big)$
\STATE $(\widehat M_{e+1},\hat\theta_{e+1},H_{e+1}) \leftarrow (\widehat M_e,\hat\theta_e,H_e)$
\IF{$\text{variant} \in \{\text{Blind},\text{Always},\text{Online-C},\text{Rule}\}$}
  \RETURN $(\widehat M_e,\hat\theta_e,H_e)$ \COMMENT{episode-local edits to $\widetilde M_e$ are discarded; learns $=$ no}
\ELSIF{$\text{variant} \in \{\text{Post-C},\text{Online+Post}\}$ \textbf{ and } (episode failed \textbf{ or } any trigger fired in $L_e$)}
  \STATE $p \leftarrow \mathrm{LLM}_{\mathrm{close}}(L_e,H_e)$
         \COMMENT{one proposal: metadata / parametric / structural / \texttt{NO-REVISION}}
\STATE $H_{e+1} \leftarrow H_e \uplus \textsc{Observations}(L_e)$
         \COMMENT{$\uplus$ inserts by observation id; ids already present contribute no further support}
  \IF{$p$ is an observed structural fact}
    \STATE $\widehat M_{e+1} \leftarrow \widehat M_e \oplus p$ \COMMENT{directly observed; no numeric gate}
  \ELSIF{$p$ implicates element $i$ \textbf{ and } \textsc{GateAccept}$(i,H_{e+1})$}
    \STATE commit $p$: $\hat\theta_{e+1}[i]\leftarrow(1-\alpha)\hat\theta_e[i]+\alpha\,\mathrm{mean}(O_i)$
           \textbf{or} $\widehat M_{e+1}\leftarrow\widehat M_e\oplus p$
  \ENDIF
\ELSIF{$\text{variant}=\text{Post-EMA}$}
  \STATE $H_{e+1} \leftarrow H_e \mathbin{\uplus} \textsc{Observations}(L_e)$
  \FOR{each known scalar $i$ with new observations in $L_e$}
    \IF{\textsc{GateAccept}$(i,H_{e+1})$}
      \STATE $\hat\theta_{e+1}[i]\leftarrow(1-\alpha)\hat\theta_e[i]+\alpha\,\mathrm{mean}(O_i)$
    \ENDIF
  \ENDFOR
\ENDIF
\RETURN $(\widehat M_{e+1},\hat\theta_{e+1},H_{e+1})$
\end{algorithmic}
\end{algorithm}

\begin{algorithm}[H]
\caption{LLM-rooted and non-LLM baselines}
\label{alg:baselines}
\begin{algorithmic}[1]
\STATE \textbf{LLM-Policy:}\ \textbf{for} each step $t$:
       $a_t \leftarrow \mathrm{LLM}(\mathrm{state}_t,\mathrm{tasklist},\mathrm{history}_{<t})$;
       execute $a_t$ \COMMENT{no planner, no persistent model}
\STATE \textbf{Step-LLM:} retain the planner/route but make one LLM consultation before each planner action \COMMENT{matched per-step reasoning cost}
\STATE \textbf{ReAct:}\ \textbf{repeat}
       $(\text{thought},a) \leftarrow \mathrm{LLM}(\mathrm{obs},\mathrm{history})$; execute $a$
       \textbf{until} answer emitted or budget exhausted \COMMENT{nothing persists across tasks}
\STATE \textbf{Reflexion (retry):}\ run ReAct; \textbf{if} task failed:
       $\rho \leftarrow \mathrm{LLM}_{\mathrm{reflect}}(\mathrm{trajectory})$;
       retry same task with $\rho$ prepended \COMMENT{buffer is per-task}
\STATE \textbf{Reflexion (persistent-log):}\ as retry, but $\rho$ is appended to a cross-episode
       buffer always in context \COMMENT{no gate}
\STATE \textbf{Reflexion+G:}\ persistent-log, but $\rho$ may affect model-relevant state
       \textbf{only if} \textsc{GateAccept} (Alg.~\ref{alg:postepisode}, line 1) holds
\STATE \textbf{Non-LLM semantic:}\ Alg.~\ref{alg:postepisode} with $\mathrm{LLM}_{\mathrm{close}}$
       replaced by a fixed keyword/role lexicon over the a11y tree
\end{algorithmic}
\end{algorithm}

{\scriptsize\noindent Reflexion's lesson $\rho$ persists in the buffer as free text, but \textsc{GateAccept} is evaluated by code on the numeric observation stream $O_i$ for the monitored parameter, never on $\rho$'s text (Appendix~N); in the LLM-free main-paper \arxivrev{Table~7} simulations the ``lesson'' is itself the structured numeric record. The persistent log therefore gains cross-episode memory without ever letting free text set the gate key.}

\clearpage
\subsection{L. WebArena Transfer---Full Task Detail}
WebArena~\citep{zhou2023webarena} is a web-agent benchmark of self-hosted functional
websites with human-authored natural-language tasks judged by functional correctness,
including unsatisfiable tasks whose correct answer is explicitly \texttt{N/A}. We use
five Shopping task templates and their original success checks in our sandboxed
reimplementation: two review lookups, one cart task, and two unsatisfiable review tasks.

The planner receives a closed-world site graph whose states are pages and whose actions
include clicking, typing, and scrolling. Its initial model contains the standard site
controls, \emph{including the reviews tab}, but not the two deviations introduced at
runtime: a promotional modal that captures the first click, and an added delay before
review content appears after the tab is opened. Separately from the planning model, a
one-time clean pass caches an accessibility-tree (a11y-tree) rendering of every modeled
page---the element tree of roles, names, and visible text that browsers expose to
assistive technology, which is also WebArena's own observation format---as the
perceptual reference for the trigger. At runtime, two deterministic diffs compare each
rendered page with its reference: a structural diff over a11y element paths and a
content diff over visible text. Any mismatch fires the trigger. Detection is therefore
entirely deterministic and makes no LLM request.

The first affected task exposes both deviations: the structural diff reports the
unmodeled promotional modal, and the content diff reports that the expected review
content is absent from the initially rendered reviews page. Post-C fails that task, as Blind
does, because its model does not yet contain the corresponding handling procedures. One
post-episode closure call, using $231$ input tokens and $161$ output tokens, stores two
procedures: dismissing the modal, and opening the reviews tab and waiting for its
content. These revisions persist, so the remaining four tasks require no further closure
calls. Across the real-LLM WebArena runs, closure committed $22$ structural atoms in total; all $22$ matched the environment, and no incorrect structural atom was made persistent.

An unsatisfiable review task is successful only when the agent reaches the reviews,
determines that no review satisfies the request, and explicitly returns an answer such as
\texttt{N/A}, \texttt{None}, or \texttt{No reviewers}. Thus, \texttt{N/A} is an epistemic
conclusion rather than a default response. Blind does not reach this
conclusion: when it cannot complete the review lookup, it returns an empty answer, which
the evaluator rejects. The semantic planner-rooted methods can instead return
\texttt{N/A} and terminate execution after inspecting the accessible review content.
ReAct and Reflexion sometimes reach the reviews but fabricate a reviewer name; trace
inspection suggests that the requested name appears elsewhere in their accumulated
textual context, although not in a matching review.

Post-EMA and the non-LLM semantic baseline each solve only the cart task. Their shared
hard-coded structural fallback dismisses the promotional modal, but neither can handle the delayed review loading nor semantically extract the review content required to determine whether a requested review exists. Consequently, all four review tasks fail.

A deviation already present in the cached clean rendering would be incorporated into the
reference and would not be detected. The monitor therefore targets runtime changes, as in
the other deviations studied in this paper. This is not a native WebArena result: the site
is our sandboxed reimplementation and the recurring interface changes are injected. The
experiment tests whether closure learns reusable browser-interface structure across tasks
and whether semantic interpretation avoids fabricated answers on unsatisfiable review
queries. The two shopping studies draw complementary things from WebArena: the
e-commerce study takes its economic scenario content (prices, substitutes, deals) and
stresses amortization across repeated shopping episodes, while this transfer study takes
its interface-and-observation mechanics and stresses portability and refusal to fabricate.

\clearpage
\subsection{M. Prompt Templates}
Templates are reproduced from the released code; \{braced\} fields are filled at
call time. Only the grid relevance/cost-benefit decision (Online-C, Phase~1) operates zero-shot; every prompt that must emit structured symbolic output---a PDDL fragment, a JSON anomaly classification, or a gate proposal---is given one few-shot example to fix the output format.
Output-format enforcement (default-to-\texttt{CONTINUE} on a missing decision
line or API error, JSON parsing) is done by the calling code, not stated in the
templates. The TextWorld and WebArena-transfer experiments use their own
templates following the same schemas; these appear in the released code.

\subsubsection*{Grid---Online-C, Phase 1 (deviation assessment)}
{\scriptsize\begin{verbatim}
SYSTEM:
You are the deviation-assessment module of a cost-aware planning agent.
The agent executes a precomputed plan in a grid world.
Domain constants: {domain_constants}

An unrecognized object has been detected by the symbolic field-of-view
monitor. Identify what it is based on its raw pixel render, and decide
whether acting on it is worth interrupting and replanning, or whether the
agent should continue.
REPLAN is justified when the object is goal-relevant: a target the goal
requires, a better target than the current one, or a shortcut that improves
the route. CONTINUE when the object is decoration, signage, equipment, or an
unrelated distractor.

USER INPUT:
LOCAL FIELD OF VIEW (3x3, agent at center):
{local_fov_grid}
legend: {fov_legend}
UNRECOGNIZED CELL CONTENT (raw render / pixel array):
{raw_pixel_array}
(Metadata: Object at location {object_loc})
GOAL: {goal_string}
CURRENT PLAN ROUTE: estimated {current_steps} steps, health_at_goal={current_health}.
CANDIDATE ROUTE VIA OBSERVATION: estimated {candidate_steps} steps,
health_at_goal={candidate_health}.

First state what the object appears to be based on the raw render, then
list two or three decision criteria, and output exactly one final line:
DECISION: REPLAN
or
DECISION: CONTINUE
\end{verbatim}}
{\scriptsize\noindent The \texttt{\{domain\_constants\}} slot is filled per
domain (step cost, per-step decay, hidden-effect magnitude, success
threshold, replan overhead). The pixel render is passed only after the
deterministic symbolic trigger has fired; the LLM plays no part in
detection.}

\subsubsection*{Grid---Online-C, Phase 2 (PDDL symbolization)}
{\scriptsize\begin{verbatim}
SYSTEM:
You are the model-update module. A decision to REPLAN has been made.
Your task is to convert the observed object into a valid PDDL entity so the
planner can use it. Output ONLY valid PDDL fragments, no prose.

[few-shot example: customer_1 at loc-2-3 -> :objects, :init, deliver-paper action]

USER INPUT:
DOMAIN FILE: {current_domain_pddl}
PROBLEM FILE: {current_problem_pddl}
OBSERVED OBJECT: {observed_object_data}

Return:
1. :objects addition (typed entity)
2. :init facts for it
3. Any new or modified actions this object affords 
(with :precondition and :effect) 
consistent with the domain.
\end{verbatim}}

\subsubsection*{Grid---Post-C closure (post-episode)}
{\scriptsize\begin{verbatim}
SYSTEM:
You are the post-episode model-revision module (OHD) of a planner-rooted agent.
You analyze the full episode trace and the current gate state to discover
hidden phenomena (e.g., hazard zones, wind corridors, rubble).

THE VALIDATION GATE. You propose; a statistical gate (code, not you) decides
what persists. Classify every phenomenon you identify:
- Dynamic: a quantity that varies or is noisy across episodes (wind strength,
  page latency, an unstable effect, a bus passing in the street). Dynamic
  proposals enter the metadata store and are committed only after sufficient
  support accumulates.
- Static: a directly observed object or structure. Static facts are written to
  the model immediately, without the gate. Never route a directly observed
  static fact through the gate, and never propose an unstable quantity as
  static.

USER INPUT:
EPISODE TRACE L_e:
{episode_trace_log}
CURRENT GATE STATE (existing dynamic support):
{gate_state_string}

[few-shot example: coffee_temp deviations over cells loc-3-2..loc-3-4 ->
 CAUSE: hidden wind corridor; TYPE: Persistent; PDDL PATCH: remove clear ...]

Respond with a brief CAUSE, then exactly one line
CLASSIFICATION: Dynamic|Static
followed by:
- if Dynamic: GATE UPDATE: <param> = <value>
- if Static: a PDDL PATCH (using `add object <...>`, `add wall-at {cells}`,
  `remove clear {cells}`, or `remove road {edges}`).
\end{verbatim}}
{\scriptsize\noindent\textbf{Mapping to the main-text terminology.} The closure response carries two labels: a \texttt{TYPE} field (\texttt{Persistent}/\texttt{Transient}) describing whether the phenomenon is stable, and a \texttt{CLASSIFICATION} field (\texttt{Dynamic}/\texttt{Static}) describing how an accepted revision enters the model (the few-shot example's \texttt{Persistent} is the \texttt{TYPE} field). \texttt{Static} is an \emph{observed structural} revision---a directly seen object or structure, written to the model immediately without the numeric gate. \texttt{Dynamic} covers both \emph{parametric} revisions (a named scalar such as page latency, updated by main-paper Eq.~1) and \emph{latent structural} revisions (an unmodeled cause inferred from accumulated outcome deviations); both enter the metadata store and commit only once the gate accepts them at support $\ge k_{\min}$---the parametric case through the numeric tests of the main text, the latent-structural case through the categorical support rule of Appendix~N. A response identifying no cause omits the \texttt{GATE UPDATE} and \texttt{PDDL PATCH} sections; the parser records this as \texttt{NO-REVISION} and the model is left unchanged.}

\subsubsection*{E-commerce---Online-C, Phase 1 (anomaly classification)}
{\scriptsize\begin{verbatim}
SYSTEM:
You are the anomaly-classification module for a cost-aware e-commerce planning
agent. We detected a deterministic mismatch (diff) between the expected page
state (from the closed-world model) and the actual rendered page.
Your task is to analyze this diff, determine its relevance to the current
shopping mission, and decide if this deviation matters enough to trigger a
potential replan.

[few-shot example: flash-sale substitute for "hot dogs" -> JSON with
 anomaly_type, is_relevant_to_mission, reasoning]

USER INPUT:
CURRENT MISSION (Goal): Items still needed: {items_left}
EXPECTED STATE: {expected_state_description}
ACTUAL RENDERED DIFF: {actual_page_diff}

TASK: Identify what type of deviation occurred based on the diff and state its
immediate significance to the current goal.
Respond in STRICT JSON format:
{ "anomaly_type": "<TYPE_OF_ANOMALY>",
  "is_relevant_to_mission": true/false,
  "reasoning": "1-2 sentences ..." }
\end{verbatim}}
{\scriptsize\noindent In the e-commerce domain the Phase-1 decision is carried by the \texttt{is\_relevant\_to\_mission} field rather than a literal decision line: \texttt{true} is the \texttt{REPLAN} branch of the main text and \texttt{false} the \texttt{CONTINUE} branch. A malformed or missing field maps to \texttt{CONTINUE} in the calling code, as in the grid templates.}

\subsubsection*{E-commerce---Online-C, Phase 2 (PDDL symbolization)}
{\scriptsize\begin{verbatim}
SYSTEM:
You are the model-update module for a cost-aware e-commerce planning agent.
A newly observed web element has been classified as highly relevant to the
current shopping mission. Your task is to convert this newly discovered product
or opportunity into a valid PDDL entity so the symbolic planner can evaluate a
new route to purchase it. Output ONLY valid PDDL fragments, no prose.

[few-shot example: Zvi chicken hot dogs at 5.00 -> :objects, product-price,
 satisfies-need, available-at]

USER INPUT:
DOMAIN FILE: {current_domain_pddl}
PROBLEM FILE: {current_problem_pddl}
CURRENT MISSION: Items still needed: {items_left}
OBSERVED ANOMALY: {anomaly_description}

Return:
1. :objects addition (typed entity for the new product).
2. :init facts for it (numeric price, the mission item category it satisfies,
   and its location/page).
3. Any new or modified actions required, if this product introduces a new
   interaction mechanism not covered by the current domain.
\end{verbatim}}

\subsection{N. Categorical and set-valued evidence} For a proposed symbolic edit $s$ (a set of hazardous cells, a removed road edge, a product substitution, a new action), the gate operates on a canonical key $\kappa(s)$ extracted by code from the structured observation record---never from the LLM's free text, which we found drifts lexically and fragments support. Support is counted per episode: $\mathrm{supp}(\kappa)=|\{e:\kappa \text{ observed in episode } e\}|$, with duplicate sightings within one episode collapsed to one, and live and post-episode records of the same event sharing one observation ID. An edit is admitted when $\mathrm{supp}(\kappa)\ge k_{\min}$. Overlapping patches that share $\kappa$ are merged by set union; patches with different keys are separate proposals; contradictory patches for the same element hold each other back until the proposal stabilizes. Directly observed structural facts bypass this categorical-support mechanism entirely, because---like the observed-structural revisions of the main text---direct evidence needs no statistical support; only latent, inferred structure must clear $\mathrm{supp}(\kappa)\ge k_{\min}$, and parametric revisions clear instead the separate numeric gate (support, magnitude, consistency).

\subsection{O. Persistence Ablation: Is the Benefit the Call or the Retention?}

Closure differs from an online reactor in two ways at once: it reasons after the episode rather than during it, and it \emph{retains} what it commits. To separate these, we add a Post-C-reset arm that makes the same post-episode closure call in every episode but discards the committed model before the next one begins. \arxivrev{All arms make fifteen closure passes over a fifteen-episode run; they differ in whether model edits and evidence survive across episodes.} The outcome is a property of the deterministic mechanism: it is identical across SAR-S3, SAR-S4, Maze-S3 and News-S3 at $k_{\min}=3$, and across providers.

\begin{table}[h]
\centering
\small
\setlength{\tabcolsep}{5pt}
\begin{tabular}{lcccc}
\toprule
Arm & success & first commit & gate commits & closure passes \\
\midrule
Post-C (persistent) & $\mathbf{80.0\%}$ & ep.~$2$ & $1$ & $15$ \\
Post-C-reset, $H_e$ retained & $0.0\%$ & ep.~$2$ & $13$ & $15$ \\
Post-C-reset, $H_e$ wiped & $0.0\%$ &--- & $0$ & $15$ \\
\bottomrule
\end{tabular}
\caption{Persistence ablation. The persistent agent commits once at episode~$2$ and rides that patch to $12/15=80\%$. The reset arm, keeping its evidence store, re-derives support and re-proposes the \emph{identical, correct} patch in each of episodes $2$--$14$---thirteen separate commits of the right answer---yet never rises above the blind planner's $0\%$, because each commit is discarded before it can be planned over. Wiping the evidence store as well leaves support permanently below $k_{\min}$, so nothing is committed at all. \arxivrev{The comparison between the persistent arm and the reset arm retaining evidence isolates the benefit of retaining reusable model structure within post-episode reasoning. It does not isolate the effect of reasoning timing.}}
\label{tab:persistence}
\end{table}

This isolates the claim in the introduction that expensive semantic reasoning is valuable here because it is \emph{converted into reusable symbolic structure}: an agent that performs the same reasoning without persisting its result gains nothing, however correct that reasoning is.

\subsection{P. Head-to-Head Comparison with Recent LLM-Rooted Web Agents}
\label{app:web-headtohead}

We performed an additional head-to-head comparison between our
planner-rooted methods and recent LLM-rooted web agents on the same
e-commerce environment and episode sequences. This is not a comparison
of native WebArena benchmark scores. Rather, both classes of methods
operate on the same underlying 15-page shopping environment, with the
same prices, page latencies, banners, task goals, and random seeds.
Our methods control the environment through A$^*$ over its page graph,
whereas the LLM-rooted agents interact with a real HTML rendering of
the same environment through a BrowserGym accessibility tree. Thus,
the environment and objective are matched, but the agents retain their
native control architectures.

The runs use 15 shoppers sequentially within each run, with one
persistent memory per method and sub-world. We use the paper's random
seeds; for FLASH\_50, seeds 0 and 1 correspond to banner-off and
banner-on conditions. Task cost is computed by the environment,
identically for both interfaces, as
\[
  0.7\,\mathrm{price} + 3\,\mathrm{page\mbox{-}load\ seconds},
\]
and success requires placing an order in which every shopping-list
item is satisfied. In the run logs, A, C, E/OHD, and C+E correspond,
respectively, to Blind, Online-C, Post-C, and Online+Post; below we use
the terminology of the paper.

\paragraph{Baselines and accounting.}
We compare against Vanilla-IB, AWM, and ASI using the ServiceNow
web-agent harness. Vanilla-IB is a \arxivrev{LLM actor with a
15-step action budget} and a pruned accessibility tree. AWM retains workflow
memory across episodes, whereas ASI performs programmatic skill
induction with execution verification. The actor is gpt-4o-mini,
matching the billing basis used for our reported token counts; AWM and
ASI use gpt-4o as their default judge. Token counts for the LLM-rooted
agents include every API call---actor, judge, induction, and auxiliary
thought-cleaning calls---while our counts use the verified
gpt-4o-mini API usage underlying the control-cost results reported in
the main paper.

Because our planner begins with a nominal site model, we additionally
run \textbf{Vanilla-IB+site model}, which receives the page graph,
nominal page latencies, and catalog in its prompt. This condition does
not reproduce planner-rooted control, but partially controls for the
prior structural information available to our methods.

Not every baseline completed every sub-world because of the cost of
the runs. In particular, Vanilla-IB+site model was run only on NOISE
and DEALS\_TRAP, AWM was not run on FLASH\_50, and ASI completed only
6 of the planned 30 FLASH\_50 episodes. Aggregate quantities below are
therefore unweighted means over the sub-worlds actually run for each
method, rather than matched averages over a common set of sub-worlds.
The per-sub-world results provide the more direct comparison.

\begin{table}[t]
\centering
\scriptsize
\setlength{\tabcolsep}{3.5pt}
\resizebox{\linewidth}{!}{
\begin{tabular}{lrrrrrrr}
\toprule
Method &
Episodes &
Success &
Task cost &
Calls/ep. &
Tokens/ep. &
\$/ep. &
Wall s/ep. \\
\midrule
Blind                  & 75 & 100\% & 39.78 & 0.0  & 0      & 0.0000 & $<0.01^\dagger$ \\
Online-C               & 75 & 100\% & 40.34 & 3.4  & 1,330  & 0.0003 & $<0.01^\dagger$ \\
Post-C                 & 75 & 100\% & 37.01 & 1.0  & 320    & 0.0001 & $<0.01^\dagger$ \\
Online+Post            & 75 & 100\% & 37.06 & 3.5  & 1,329  & 0.0003 & $<0.01^\dagger$ \\
\midrule
Vanilla-IB             & 75 & 40\%  & 44.92 & 9.9  & 26,021 & 0.0043 & 95.5 \\
Vanilla-IB+site model  & 30 & 90\%  & 42.57 & 7.3  & 23,843 & 0.0039 & 60.5 \\
AWM                    & 42 & 14\%  & 46.39 & 15.0 & 36,979 & 0.0061 & 91.0 \\
ASI                    & 51 & 10\%  & 51.45 & 17.0 & 42,151 & 0.0070 & 128.8 \\
\bottomrule
\end{tabular}}
\caption{Overall head-to-head comparison. Success and the other aggregate
quantities are unweighted over the sub-worlds actually executed for each
method. Task cost is measured only on successful episodes and should
therefore not be compared without also considering success rate.
$^\dagger$For our methods, wall time in this table is planner and environment
compute only and excludes LLM API latency; each real LLM call adds
approximately 2--5 seconds. The LLM-rooted agents' wall times include
browser interaction and all API calls.}
\label{tab:web-headtohead-overall}
\end{table}

Table~\ref{tab:web-headtohead-overall} shows a large difference in
reliability and LLM usage. All planner-rooted variants solve every
executed episode, whereas Vanilla-IB averages $40\%$ success, AWM
$14\%$, and ASI $10\%$ over their executed sub-worlds. The fact that
Blind also achieves $100\%$ success is important: \arxivrev{the reliability gap
should not be attributed specifically to closure. The comparison is between systems with different control interfaces and access to the nominal site model.} Closure instead
affects how discrepancies are incorporated and amortized across
episodes.

Among the methods that invoke an LLM, Post-C uses only 320 tokens per
episode on average, compared with 26,021 for Vanilla-IB, 36,979 for
AWM, and 42,151 for ASI. Giving Vanilla-IB the nominal site model
substantially improves its success on the two sub-worlds tested, from
the corresponding standard Vanilla-IB results to an aggregate $90\%$,
but its LLM usage remains 23,843 tokens per episode.

\begin{table}[t]
\centering
\scriptsize
\setlength{\tabcolsep}{3pt}
\resizebox{\linewidth}{!}{
\begin{tabular}{lcccccccc}
\toprule
Sub-world &
Blind &
Online-C &
Post-C &
Online+Post &
Vanilla-IB &
Vanilla-IB+site &
AWM &
ASI \\
\midrule
NOISE &
100\% (15/15) &
100\% (15/15) &
100\% (15/15) &
100\% (15/15) &
20\% (3/15) &
80\% (12/15) &
7\% (1/15) &
0\% (0/15) \\

DEALS\_TRAP &
100\% (15/15) &
100\% (15/15) &
100\% (15/15) &
100\% (15/15) &
87\% (13/15) &
100\% (15/15) &
20\% (3/15) &
27\% (4/15) \\

LYING\_AD &
100\% (15/15) &
100\% (15/15) &
100\% (15/15) &
100\% (15/15) &
27\% (4/15) &
--- &
17\% (2/12) &
13\% (2/15) \\

FLASH\_50 &
100\% (30/30) &
100\% (30/30) &
100\% (30/30) &
100\% (30/30) &
27\% (8/30) &
--- &
--- &
0\% (0/6) \\
\bottomrule
\end{tabular}}
\caption{Per-sub-world success rates. Dashes indicate conditions that
were not run.}
\label{tab:web-headtohead-success}
\end{table}

The success results in Table~\ref{tab:web-headtohead-success} show that
the aggregate difference is not caused by a single difficult
sub-world. Standard Vanilla-IB ranges from $20\%$ to $87\%$ success;
AWM reaches at most $20\%$ on the three sub-worlds in which it was
run, and ASI reaches at most $27\%$. Providing Vanilla-IB with the
nominal site model raises success to $80\%$ in NOISE and $100\%$ in
DEALS\_TRAP, reinforcing the importance of explicit structural
knowledge while also showing that supplying such information in an
LLM prompt does not reproduce the behavior of a planner operating
directly over that structure.

\begin{table}[t]
\centering
\scriptsize
\setlength{\tabcolsep}{4pt}
\resizebox{\linewidth}{!}{
\begin{tabular}{lrrrrrrrr}
\toprule
Sub-world &
Blind &
Online-C &
Post-C &
Online+Post &
Vanilla-IB &
Vanilla-IB+site &
AWM &
ASI \\
\midrule
NOISE       & 38.03 & 38.03 & 32.39 & 32.39 & 45.93 & 32.99 & 63.23 & --- \\
DEALS\_TRAP & 48.30 & 53.10 & 48.81 & 48.94 & 53.33 & 52.15 & 52.15 & 53.99 \\
LYING\_AD   & 23.78 & 23.78 & 22.24 & 22.65 & 29.80 & ---   & 23.79 & 48.91 \\
FLASH\_50   & 49.00 & 46.45 & 44.58 & 44.24 & 50.61 & ---   & ---   & --- \\
\bottomrule
\end{tabular}}
\caption{Mean task cost on successful episodes; lower is better. Because
the LLM-rooted baselines have much lower success rates in several
sub-worlds, their conditional costs should not be interpreted
independently of Table~\ref{tab:web-headtohead-success}.}
\label{tab:web-headtohead-taskcost}
\end{table}

Table~\ref{tab:web-headtohead-taskcost} reports task cost conditional
on success. The conditioning matters: for example, ASI's values in
DEALS\_TRAP and LYING\_AD are computed from only four and two
successful episodes, respectively. Nevertheless, the table provides a
useful secondary measure of solution quality once a task is
successfully completed. Post-C and Online+Post improve over the Blind
planner in NOISE, LYING\_AD, and FLASH\_50. In DEALS\_TRAP their
full-run means include the episodes required to acquire the recurring
cost information; as shown below, their late-episode costs return to
the blind planner's $48.30$.

\begin{table}[t]
\centering
\scriptsize
\setlength{\tabcolsep}{4pt}
\resizebox{\linewidth}{!}{
\begin{tabular}{lrrrrrrrr}
\toprule
Sub-world &
Blind &
Online-C &
Post-C &
Online+Post &
Vanilla-IB &
Vanilla-IB+site &
AWM &
ASI \\
\midrule
NOISE       & 0 & 2,160 & 318 & 2,223 & 31,609 & 28,031 & 35,991 & 39,466 \\
DEALS\_TRAP & 0 & 2,006 & 323 & 2,046 & 15,159 & 19,654 & 35,065 & 38,603 \\
LYING\_AD   & 0 &   881 & 308 &   446 & 33,427 & ---    & 39,880 & 46,205 \\
FLASH\_50   & 0 &   273 & 330 &   603 & 23,890 & ---    & ---    & 44,330 \\
\bottomrule
\end{tabular}}
\caption{LLM tokens per episode, counting all API calls.}
\label{tab:web-headtohead-tokens}
\end{table}

\begin{table}[t]
\centering
\scriptsize
\setlength{\tabcolsep}{4pt}
\resizebox{\linewidth}{!}{
\begin{tabular}{lrrrrrrrr}
\toprule
Sub-world &
Blind &
Online-C &
Post-C &
Online+Post &
Vanilla-IB &
Vanilla-IB+site &
AWM &
ASI \\
\midrule
NOISE       & 0.0 & 7.0 & 1.0 & 7.1 & 12.0 & 8.6 & 14.1 & 15.5 \\
DEALS\_TRAP & 0.0 & 4.0 & 1.0 & 4.1 &  6.1 & 6.0 & 15.0 & 19.1 \\
LYING\_AD   & 0.0 & 2.0 & 1.0 & 1.3 & 12.0 & --- & 16.0 & 14.7 \\
FLASH\_50   & 0.0 & 0.5 & 1.0 & 1.5 &  9.4 & --- & ---  & 18.8 \\
\bottomrule
\end{tabular}}
\caption{LLM calls per episode.}
\label{tab:web-headtohead-calls}
\end{table}

Tables~\ref{tab:web-headtohead-tokens}
and~\ref{tab:web-headtohead-calls} expose the control-cost difference
directly. Post-C uses approximately one call and $308$--$330$ tokens
per episode in every sub-world. By contrast, the standard LLM-rooted
agents make between roughly 6 and 19 calls per episode in the
conditions shown and consume tens of thousands of tokens. Online-C and
Online+Post use more LLM calls than Post-C because they can also react
during an episode, but remain substantially below the LLM-rooted
agents in token use.

\paragraph{Cross-episode amortization.}
The benchmark consists of repeated tasks precisely so that a persistent
method can amortize information acquired in earlier episodes.
Table~\ref{tab:web-headtohead-learning} compares mean task cost during
episodes 0--4 and 10--14, considering successful episodes only.

\begin{table}[t]
\centering
\scriptsize
\setlength{\tabcolsep}{3pt}
\resizebox{\linewidth}{!}{
\begin{tabular}{lrrrrrrrrrr}
\toprule
& \multicolumn{2}{c}{Post-C}
& \multicolumn{2}{c}{Online+Post}
& \multicolumn{2}{c}{AWM}
& \multicolumn{2}{c}{ASI}
& \multicolumn{2}{c}{Vanilla-IB} \\
\cmidrule(lr){2-3}
\cmidrule(lr){4-5}
\cmidrule(lr){6-7}
\cmidrule(lr){8-9}
\cmidrule(lr){10-11}
Sub-world &
0--4 & 10--14 &
0--4 & 10--14 &
0--4 & 10--14 &
0--4 & 10--14 &
0--4 & 10--14 \\
\midrule
NOISE &
34.12 & 31.52 &
34.12 & 31.52 &
--- & --- &
--- & --- &
47.62 & --- \\

DEALS\_TRAP &
49.84 & 48.30 &
50.22 & 48.30 &
52.15 & --- &
--- & 52.15 &
52.15 & 56.00 \\

LYING\_AD &
23.01 & 21.86 &
23.86 & 21.86 &
23.79 & --- &
68.02 & --- &
26.79 & --- \\

FLASH\_50 &
45.94 & 43.90 &
44.92 & 43.90 &
--- & --- &
--- & --- &
48.77 & 50.80 \\
\bottomrule
\end{tabular}}
\caption{Mean task cost over successful episodes early (episodes 0--4)
and late (episodes 10--14) in each run. A dash means that the method
was not run in that condition or that there were no successful
episodes in the corresponding window.}
\label{tab:web-headtohead-learning}
\end{table}

Post-C and Online+Post show the expected amortization. In NOISE,
Post-C falls from $34.12$ in episodes 0--4 to $31.52$ in episodes
10--14 after learning the slow page. Corresponding changes are
$49.84\!\rightarrow\!48.30$ in DEALS\_TRAP,
$23.01\!\rightarrow\!21.86$ in LYING\_AD, and
$45.94\!\rightarrow\!43.90$ in FLASH\_50. Online+Post converges to
the same late-episode costs. AWM and ASI retain a workflow or skill
library across episodes, but the available successful episodes show
no comparable downward trend. This comparison is necessarily
descriptive because their low success rates leave several early or
late windows empty.

\paragraph{Judge audit.}
AWM and ASI use an LLM judge to determine whether a trajectory is
successful and therefore eligible for workflow or skill induction.
Because the environment itself supplies an exact success criterion,
we can compare that judgment directly with the environment's verdict.

\begin{table}[t]
\centering
\small
\setlength{\tabcolsep}{5pt}
\begin{tabular}{llrrr}
\toprule
Sub-world & Method & Judged &
Env. failures accepted &
Env. successes rejected \\
\midrule
NOISE       & ASI & 15 & 0 & 0 \\
NOISE       & AWM & 15 & 0 & 0 \\
DEALS\_TRAP & ASI & 15 & 5 & 0 \\
DEALS\_TRAP & AWM & 15 & 0 & 0 \\
LYING\_AD   & ASI & 15 & 0 & 1 \\
LYING\_AD   & AWM & 12 & 0 & 0 \\
FLASH\_50   & ASI &  6 & 1 & 0 \\
\bottomrule
\end{tabular}
\caption{Audit of the LLM judge used to gate workflow/skill induction
against the environment's exact success criterion.}
\label{tab:web-headtohead-judge}
\end{table}

The judge mismatch is consequential because a falsely accepted
trajectory may become training material for persistent behavior. In
DEALS\_TRAP, ASI's judge accepts five environment failures as
successes. The observed failure mode is particularly simple: an agent
can place an order while some requested items are missing, after which
the confirmation page superficially resembles a successful
trajectory. ASI subsequently induced three skills---\texttt{navigate\_to\_page},
\texttt{add\_product\_to\_cart}, and \texttt{place\_order}---from such
failed DEALS\_TRAP trajectories, and their subsequent test replay was
accepted by the same judge. One FLASH\_50 failure was likewise
accepted, while one genuine LYING\_AD success was rejected. We treat
this analysis as diagnostic rather than as a primary performance
comparison. It nevertheless illustrates a potential failure mode of
persistent adaptation when the mechanism deciding what to retain is
itself an LLM. In our architecture, semantic interpretation may be
provided by an LLM, but the validation gate operates in code over
environment observations and statistical evidence rather than over
the LLM's textual judgment of task success.

\paragraph{Observed baseline failure modes.}
Inspection of the LLM-agent traces revealed several recurring failure
modes: placing an order before the cart was complete; adding the same
product twice and therefore paying for it twice; searching for a
product on the wrong page and repeatedly clicking the same element
until the step limit; and, for AWM, repeatedly executing a stored
dead-end workflow in DEALS\_TRAP. These observations are qualitative
diagnostics and are not used in the quantitative comparison above.

The DEALS\_TRAP runs also illustrate the difference between storing a
behavioral trace and correcting the model used for subsequent
planning. The methods initially encounter the same $52.15$ bait
solution. After sufficient evidence, the closure-based methods learn
the hidden slow-page cost and subsequently return to a task cost of
$48.30$.

\paragraph{Harness and reproducibility checks.}
We performed several checks to ensure that differences were not
artifacts of the two execution interfaces. A scripted browser episode
reproduces the planner's NOISE task cost exactly ($38.03$), confirming
that the cost computation is shared across the planner and browser
interfaces. Browser page-element identifiers were stable across
steps. BrowserGym's default 500\,ms click timeout was increased to
4\,s using its documented fix, preventing genuine page delays from
being treated as browser failures. Each run maintained its own API
usage file, from which the token counts above were obtained.

ASI's FLASH\_50 experiment was stopped after 6 of the planned 30
episodes to cap experimental spending, and Vanilla-IB+site model was
run only on NOISE and DEALS\_TRAP; these omissions are represented
explicitly by dashes in the tables rather than being imputed. For
reference, total real API expenditure for all runs used in this
head-to-head study, including aborted attempts, was \$2.17.

\ifsupplementinmain
  \expandafter 
\fi

\bibliographystyle{ACM-Reference-Format}
\bibliography{references,refs_kitchen}

\end{document}

\end{document}